\documentclass[11pt]{article}
\usepackage[T1]{fontenc}
\usepackage{lmodern}
\usepackage[margin=1in]{geometry}
\usepackage{microtype}
\usepackage{graphicx}
\usepackage{booktabs}
\usepackage{enumitem}
\usepackage{amsmath,amssymb,amsthm}
\usepackage[round]{natbib}
\usepackage{xcolor}
\usepackage{hyperref}
\definecolor{linkblue}{rgb}{0,0.08,0.45}
\hypersetup{colorlinks=true,linkcolor=linkblue,citecolor=linkblue,urlcolor=linkblue,
  pdfauthor={Yuxin Zhang},
  pdftitle={Scores Are Not Selections: Sampling Regimes of Score-Based Data Selection}}
\graphicspath{{figures/}}
\newsavebox{\fittabbox}
\newenvironment{fittab}{\begin{lrbox}{\fittabbox}}{\end{lrbox}\ifdim\wd\fittabbox>\textwidth\resizebox{\textwidth}{!}{\usebox{\fittabbox}}\else\usebox{\fittabbox}\fi}

\title{Scores Are Not Selections:\\ Sampling Regimes of Score-Based Data Selection}
\author{Yuxin Zhang\\ \texttt{zyx0030412@gmail.com}}
\date{}

\begin{document}
\maketitle

\begin{abstract}
Score-based data selection methods choose pretraining data by scoring examples and then sampling with a temperature or taking the top $k$.
Papers describe these methods by their scores and evaluate them by the trained models; between the two, the score spread relative to the temperature decides whether the sampler behaves like uniform sampling, a tilt or top-$k$, and the papers do not report which.
We measure this regime in the released code of OPUS, DSIR, QuRating and ODM.
OPUS samples almost uniformly, DSIR's importance resampling is close to top-$k$, and the command documented in QuRating's repository selects exact top-$k$, whereas its paper samples in a moderate tilt.
Changing the regime with the scores held fixed changes the trained model: QuRating's documented command trains a model 0.16 nats worse on held-out SlimPajama than the paper's sampling at 124M parameters and 0.22 nats worse at 350M, yet a better one on ARC-Easy and SciQ.
DSIR resampling and top-$k$, which share a regime, train equivalent models, as do released OPUS and uniform sampling.
Classical order-sampling formulas predict the regime from the scores near the selection cutoff.
A gain reported for a score-based selector should therefore come with the regime of its sampler.
\end{abstract}

\smallskip\noindent Code and results: \url{https://github.com/zyx0030412-commits/score-selection-regimes}

\section{Introduction}
\label{sec:intro}

Score-based data selection is a standard step in language model pretraining \citep{albalak2024survey}.
Methods for online gradient selection \citep{wang2026opus}, offline importance resampling \citep{xie2023dsir}, learned quality rating \citep{wettig2024qurating} and domain mixing \citep{xie2023doremi,albalak2023odm} share a two-step pattern: they compute a scalar score for each candidate example or domain, divide the scores by a temperature, and draw a subset by softmax or Gumbel-top-$k$ sampling.
The papers support their mechanisms with ablations that contrast soft sampling with deterministic top-$k$, or the proposed selector with uniform sampling.

In the released default configuration of OPUS \citep{wang2026opus}, the standard deviation of the scores is about $10^{-6}$ of the sampling temperature.
The rescaled logits are therefore nearly constant, and the sampler is almost exactly uniform.
When the OPUS sampler and a uniform sampler share their random draws, a 124M-parameter model trained with OPUS receives the same batches as one trained uniformly at all 2,000 steps (Section~\ref{sec:train-opus}).

The example shows that a data selection pipeline has three levels, and that a change at one level need not reach the next:
\begin{itemize}[leftmargin=1.4em,itemsep=0pt,topsep=2pt]
\item \textbf{Scores:} the value that the method assigns to each candidate.
\item \textbf{Selection:} the distribution of the selected set that the sampler induces from the scores.
\item \textbf{Trained model:} the model obtained from the selected data.
\end{itemize}
OPUS changes its scores at every step without changing its selection, and two different selections can train similar models.
Papers describe a method by its scores and evaluate it by its trained models, so the selection between the two is rarely measured.

\begin{figure*}[t]
\centering
\includegraphics[width=\textwidth]{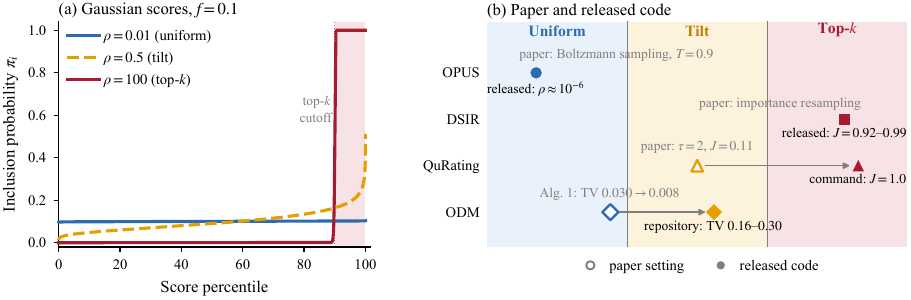}
\caption{\textbf{The score spread relative to the temperature places four released data selection methods in regimes that differ from their paper descriptions.}
(a) Inclusion probability $\pi_i$ of Gumbel-top-$k$ sampling against score percentile, for Gaussian scores at selection fraction $f = 0.1$: at $\rho = \mathrm{sd}(s)/T = 0.01$ every example is kept with probability close to $f$ (uniform), at $\rho = 0.5$, QuRating's setting, the probability rises smoothly with the score (tilt), and at $\rho = 100$ it is a step at the top-$k$ cutoff (shaded: the top-$k$ set).
(b) Measured regime of each released implementation (filled markers) and of the paper's own setting where the paper fixes one that we can run (hollow markers); marker color gives the regime, and gray text each paper's description. ODM values come from simulation, with TV measured to equal domain weights.}
\label{fig:regimes}
\end{figure*}

For any selector that passes scores through a temperature, the score spread relative to the temperature, and more precisely the score density near the selection cutoff, decides which of three \emph{regimes} the selector occupies: \emph{uniform} sampling, an intermediate \emph{tilt}, or deterministic \emph{top-$k$}.
The papers we study do not report where their released samplers fall on this axis, and the released implementations of four methods from four families fall in different regimes.
OPUS samples almost uniformly, and DSIR's importance resampling is close to top-$k$.
The command documented in QuRating's repository omits the sampling flag and therefore selects exact top-$k$, whereas the paper samples at $\tau = 2$, a moderate tilt.
In simulation, ODM's published Algorithm~1 moves from a mild tilt toward equal domain weights, whereas the updaters in its repository, which differ from the algorithm, hold a fixed tilt (Figure~\ref{fig:regimes}).

With the scores held fixed, the regime changes the trained model.
In our controls, QuRating's documented command trains a model 0.16 nats worse on held-out SlimPajama than sampling at $\tau = 2$ at 124M parameters and 0.22 nats worse at 350M, yet it is better on FineWeb-Edu and, at 350M, on ARC-Easy and SciQ; the QuRating paper reports the same gap in perplexity, 10.59 for top-$k$ against 8.91 for $\tau = 2$.
Raising DSIR's temperature from the released near-top-$k$ setting into the tilt regime recovers 44\% of the loss that top-$k$ incurs on general Pile text, although on the target the tilt stays close to top-$k$.
Within the uniform and the top-$k$ regimes, the rules we compared train equivalent models.
DSIR attributes a 0.9-point GLUE gain over top-$k$ to importance resampling, which it describes as trading off relevance and diversity \citep{xie2023dsir}; the two procedures select 96\% of the same examples and train models whose held-out losses agree within 0.023 nats.
Released OPUS trains like uniform sampling, so the gain over random selection in the OPUS paper's own ablation cannot come from its released sampler (Section~\ref{sec:train-opus}).
Between these two regimes lies the tilt regime, where the temperature is a hyperparameter in its own right: QuRating tilts at $\tau = 0.62$ and $\tau = 2$ train different models.

Our contributions are as follows:
\begin{itemize}[leftmargin=1.4em,itemsep=2pt,topsep=3pt]
\item \textbf{The released implementations of four methods from four families occupy different regimes.} We measure the score spread relative to the temperature, the expected Jaccard overlap $J$ with top-$k$, and the total variation distance to uniform for OPUS, DSIR, QuRating and ODM (Section~\ref{sec:methods}).
\item \textbf{The regime changes the trained model.} At 124M parameters, QuRating's documented top-$k$ command and its sampling at $\tau = 2$ train different models, as do two QuRating tilts at different temperatures, and a DSIR tilt recovers 44\% of the loss of top-$k$ on general text. DSIR resampling and top-$k$ train equivalent models, and released OPUS reproduces uniform training under a shared random stream. The QuRating difference and the DSIR equivalence hold again at 350M parameters (Section~\ref{sec:train}).
\item \textbf{The score density at the cutoff locates the top-$k$ edge.} Classical order-sampling formulas \citep{hajek1981sampling,rosen1997asymptotic,kool2019stochastic} reproduce the measured selection of 25 held-out set selectors within 0.005. A rule based on the score spread alone misclassifies six of them, all with heavy-tailed or skewed scores, while a rule based on the mean absolute deviation and the hazard at the cutoff classifies all 25 (Section~\ref{sec:phase}).
\end{itemize}

\section{Setup: Selection Regimes}
\label{sec:setup}

We analyze selectors that choose $k$ examples without replacement from a pool of $N$ candidates (selection fraction $f = k/N$) using logits $a_i = s_i / T$, where $s_i$ is the score of example $i$ and $T > 0$ is the temperature.
Gumbel-top-$k$ sampling adds independent $\mathrm{Gumbel}(0,1)$ noise to each $a_i$ and keeps the $k$ largest values; it is equivalent to successive softmax sampling without replacement \citep{kool2019stochastic} and to weighted reservoir sampling \citep{efraimidis2006weighted}.
DSIR and QuRating's \texttt{-{}-sample} path use this form directly.
OPUS draws examples one at a time from a Boltzmann distribution with an additional redundancy term, and ODM samples domains with replacement from a softmax mixture.
All four methods therefore depend on the scale of the logits in the same way.
Lowering $T$ moves each of these samplers from uniform sampling toward top-$k$ \citep{wettig2024qurating,fan2026optiselect}.

We summarize a selection distribution with three quantities.
Let $S$ be the selected set of size $k$ and $\mathrm{Top}_k$ the set of the $k$ highest-scoring examples.
First, $J = \mathbb{E}[|S \cap \mathrm{Top}_k| / |S \cup \mathrm{Top}_k|]$ is the expected Jaccard overlap with top-$k$; under uniform sampling $J \approx f / (2 - f)$ for large $N$.
Second, with $\pi_i = \Pr(i \in S)$ the inclusion probability of example $i$, $\mathrm{TV}_{\mathrm{inc}} = \frac{1}{2}\sum_{i=1}^{N} |\pi_i / k - 1/N|$ is the total variation distance between the expected selected mixture and the pool.
By data processing, $\mathrm{TV}_{\mathrm{inc}}$ is a lower bound on the total variation distance $\mathrm{TV}_{\mathrm{set}}$ between the law of $S$ and uniform $k$-subset sampling, and unlike $\mathrm{TV}_{\mathrm{set}}$ it remains computable for large $N$.
Third, where exact subset enumeration or an analytical coupling bound is tractable, as for OPUS pools, we also report $\mathrm{TV}_{\mathrm{set}}$.
We call a selector \emph{uniform} when $\mathrm{TV}_{\mathrm{inc}} < 0.01$, \emph{top-$k$} when $J > 0.9$, and a \emph{tilt} otherwise (Figure~\ref{fig:regimes}a).
For a set selector, uniform means that selection leaves the pool distribution unchanged. A domain mixture over $K$ domains, such as ODM, has no top-$k$ set; we call it uniform when its TV to equal weights is below 0.01 (equal weights can themselves be far from the natural mixture) and top-$k$ when that TV exceeds $0.9(1 - 1/K)$. All selection fractions we study are at most 0.5, where no selector can meet both the uniform and the top-$k$ condition.
These thresholds are conventions. Under 12 alternative pairs (uniform for TV below 0.005 to 0.05, top-$k$ for $J$ above 0.8 to 0.95) and a rule on chance-corrected $J$, only configurations near an edge change label, such as DSIR with 128-word chunks at $J = 0.92$ and ODM's Algorithm~1 (Appendix~\ref{app:thresh}).

The regime describes the selection at two levels, the inclusion probabilities ($J$, $\mathrm{TV}_{\mathrm{inc}}$) and the law of the whole subset ($\mathrm{TV}_{\mathrm{set}}$).
It connects to training through the expected gradient: with per-example gradients bounded by $G$, two selectors whose inclusion distributions are at TV $\delta$ have expected batch gradients within $2G\delta$ at every step (Appendix~\ref{app:theory}).
Section~\ref{sec:train} tests the third level, the trained model, directly.

To locate a method on this axis from its score vector, we use the classical large-$N$ theory of order sampling \citep{hajek1981sampling,rosen1997asymptotic} in the threshold form of \citet[][Section~4.2]{kool2019stochastic}.
For large $N$, the inclusion probabilities are approximately
\begin{equation}
\label{eq:inclusion}
\pi_i \approx 1 - \exp\!\left(-e^{a_i - \theta}\right), \qquad \sum_{i=1}^{N} \pi_i = k,
\end{equation}
where the deterministic threshold $\theta$ replaces the random $k$-th order statistic; Equation~\eqref{eq:inclusion} gives $J$ and $\mathrm{TV}_{\mathrm{inc}}$ without running the sampler.
The same mechanism underlies the collapse of exponential weights in importance sampling as the log-weight variance grows \citep{snyder2008obstacles,bengtsson2008curse}.
With standardized scores $x_i = (s_i - \bar{s}) / \mathrm{sd}(s)$ and $\rho = \mathrm{sd}(s) / T$, Equation~\eqref{eq:inclusion} gives two regime edges (derived in Appendix~\ref{app:theory}):
\begin{align}
\rho_u(f) &= \frac{0.02\, f}{(1 - f)\,\lambda_0\,\mathrm{MAD}}, & \lambda_0 &= -\ln(1 - f), \label{eq:rho_u} \\
\rho_k(f) &\approx 9.34\, h_f, & h_f &= p(x_f) / f, \label{eq:rho_k}
\end{align}
where $\mathrm{MAD} = \mathbb{E}|x|$, $p$ is the density of the standardized scores, and $h_f$ is their hazard at the $(1-f)$ quantile $x_f$.
The uniform edge $\rho_u$ varies little: it is 0.025 to 0.036 for Gaussian scores and 0.09 to 0.13 for the heavy-tailed scores of the DSIR package defaults.
The top-$k$ edge $\rho_k$ varies much more, from about 4 to 1,000 across score shapes, because it depends on the score density at the cutoff: a heavy left tail inflates $\mathrm{sd}(s)$ without separating the scores near the cutoff and raises $\rho_k$ by an order of magnitude.

\section{Regimes of Four Released Methods}
\label{sec:methods}

The released implementations of four methods, one each from online gradient selection, offline importance resampling, quality-rated sampling and online domain mixing, occupy all three regimes (Table~\ref{tab:methods}). OPUS is near uniform (Section~\ref{sec:opus}), DSIR and QuRating's documented command are close to top-$k$ (Sections~\ref{sec:dsir} and~\ref{sec:qurating}), QuRating's sampling at $\tau = 2$ is a tilt, and ODM's paper algorithm and repository updaters differ (Section~\ref{sec:odm}). Section~\ref{sec:phase} shows that the score density at the cutoff, and not the score spread alone, places them.

\subsection{OPUS: Near-Uniform Selection}
\label{sec:opus}

OPUS \citep{wang2026opus} scores each candidate in a pool by projecting its preconditioned gradient onto a proxy gradient, subtracts an iterative Gram redundancy penalty, and selects $k$ examples one at a time by Boltzmann sampling at temperature $T = 0.9$.
At every scale we checked, its selection is almost uniform.
Replaying the numerical score example printed in the OPUS paper's appendix ($0.00333$ to $0.00589$) through the released sampler gives a first-draw TV to uniform of $2.2 \times 10^{-4}$.
At the paper's model scale, we ran the released scorer along a GPT-2 Large trajectory trained on uniformly drawn FineWeb batches with the Muon and DistAdam learning rates that the paper gives for GPT-2 XL, held constant (sequence length 8,192, against the paper's 24,576), on 8 fixed pools ($N=32$, $k=16$) at checkpoints from step 0 to step 3,000 (Appendix~\ref{app:opus}).
The median $\mathrm{std}(s)/T$ is $8.6 \times 10^{-4}$ at step 0, $2.8 \times 10^{-6}$ at step 500 and $7.6 \times 10^{-6}$ at step 3,000, and the upper bound on set-level TV to uniform is at most $4.6 \times 10^{-5}$ at every checkpoint from step 50 on.
At step 0 the optimizer state is empty and the scorer omits the step scale, so the scores are about 100 times larger than at step 50.

The small spread comes from the optimizer step size inside the released score.
In the released Muon setting, the score of a candidate on an $m \times n$ weight matrix is the inner product of its preconditioned gradient with the proxy gradient, multiplied by the effective Muon step $\eta_t \sqrt{\max(1, m/n)}\,(1 - \mu_t^2)$ and by $1/\sqrt{mn}$ (Appendix~\ref{app:opus}).
For GPT-2 Large ($\eta_t = 10^{-2}$, $\mu_t = 0.95$, $m = n = 1{,}280$), this factor is $7.6 \times 10^{-7}$, while the temperature stays at $T = 0.9$.
The factor depends only on the learning rate, the momentum and the matrix shape, not on the batch or the pool size; to reach the uniform edge at the paper's batch size, the gradient inner products it multiplies would have to be more than 4,000 times larger than those we measure.
Multiplying both learning rates by 10 at step 500 multiplies $\mathrm{std}(s)$ by 10.05.
The regime of OPUS is therefore set by the learning rate as much as by the temperature, and the same $T$ gives different regimes under different learning rates.

\subsection{DSIR: Importance Resampling Is Close to \texorpdfstring{Top-$k$}{Top-k}}
\label{sec:dsir}

DSIR \citep{xie2023dsir} estimates log importance weights $\log w_i$ on hashed $n$-gram features to match a target distribution and draws examples by Gumbel-top-$k$ resampling, which the paper motivates as trading off relevance and diversity.
We ran the official package (\texttt{data-selection} 1.0.3) on the Pile with a Wikipedia plus PG-19 target in two configurations: 642k chunks of 128 words, as in the paper, and 177k whole documents with the package defaults; our replica matches the official \texttt{DSIR.resample} output element for element (Appendix~\ref{app:dsir}).
With 128-word chunks, $\mathrm{std}(\log w) = 166$ against unit Gumbel noise, and $J = 0.908$, $0.920$ and $0.940$ at $f = 1\%$, $3\%$ and $10\%$ over 20 seeds.
In the 7.0M-chunk pool of our training controls, at the paper's $f = 6\%$, $J = 0.931$.
With package defaults, $\mathrm{std}(\log w) = 3{,}096$ and $J = 0.998$, $0.994$ and $0.989$.
At the package's implicit temperature $T = 1$, resampling is therefore close to top-$k$.
The regime follows from the scale of $\log w$: standardizing it to $\rho = 1$, or dividing it by token length, moves DSIR into a tilt: $\mathrm{TV}_{\mathrm{inc}}$ is 0.14 to 0.17 with 128-word chunks and 0.06 to 0.11 with package defaults (Appendix~\ref{app:dsir}).
The overlap with top-$k$ stays near its uniform level ($J = 0.026$ against $0.015$ at $f = 3\%$), because a tilt at $\rho = 1$ raises the inclusion rate of the top-$f$ set only to 1.8 to 2.7 times $f$.

Writing $\log w = L \cdot \mu$, token length $L$ times mean per-token log-ratio $\mu$, explains DSIR's length behavior: because $\mathrm{sd}(\log w)$ grows with $L$, long documents with $\mu > 0$ dominate the extreme right tail. On whole documents, top-$k$ at $f = 3\%$ therefore prefers long documents (median 2,931 tokens against 394 in the pool) and at $f = 50\%$ short ones, while on 128-word chunks it prefers slightly shorter chunks, as \citet{kim2026lexical} report (Appendix~\ref{app:dsir}).

\subsection{QuRating: The Documented Command Is \texorpdfstring{Top-$k$}{Top-k}}
\label{sec:qurating}

QuRating \citep{wettig2024qurating} rates documents on four quality criteria, normalizes the ratings to unit variance, and samples without replacement at temperature $\tau = 2$, so that $\rho = 0.5$.
The QuRating paper discusses the limits $\tau \to 0$ (top-$k$) and $\tau \to \infty$ (uniform).
We ran the official \texttt{select\_subset.py} helpers on QuRatedPajama-1B shard~0 (58,824 documents, 60.2M tokens) with a 10\% token budget (Appendix~\ref{app:qurating}).
The command documented in the repository README (\texttt{-{}-temperature 2.0 -{}-normalize} without \texttt{-{}-sample}) rescales the scores monotonically and adds no Gumbel noise, so it selects exactly the top-$k$ set, for all four criteria and with or without domain stratification.
Sampling at $\tau = 2$ with \texttt{-{}-sample}, as described in the paper, is a moderate tilt.
On educational value, its TV to uniform is 0.186, and the highest decile of ratings is selected 5.3 times as often as the lowest (0.200 against 0.038).
Its $J = 0.111$ stays close to the uniform level of 0.052, because at small $f$ the overlap with top-$k$ responds weakly to a moderate tilt.

\subsection{ODM: The Paper and the Repository Differ}
\label{sec:odm}

Online Data Mixing \citep[ODM;][]{albalak2023odm} adapts sampling weights over 22 Pile domains with an EXP3-style bandit whose exploration rate $\varepsilon_t$ decays over training.
The ODM paper reports that its learned weights stay closer to uniform than the natural Pile proportions.
We simulate the paper's Algorithm~1 and the two updater classes of the released repository (\texttt{SmoothedMean} and \texttt{Exp3}) for 100k steps, with per-domain loss trajectories of Pythia-160m as rewards, over 5 seeds (Appendix~\ref{app:odm}).
Algorithm~1 moves from a mild tilt toward equal weights as $\varepsilon_t$ decays: with summed rewards, as printed, its TV to uniform is 0.030, 0.012 and 0.008 at steps 10k, 40k and 100k ($\alpha = 0.5$), with logit standard deviation 0.084, 0.034 and 0.022.
Averaging the rewards instead of summing them, as the repository does, lowers these values to 0.014, 0.008 and 0.005; initialization and warm-up change TV by at most 0.003.
All Algorithm~1 variants stay at TV 0.46 from the natural Pile mixture. The cumulative proportions that the ODM paper plots lag behind but follow the same path (Appendix~\ref{app:odm}).
The repository updaters differ algebraically from Algorithm~1: \texttt{SmoothedMean} drops the importance weighting and cancels $\varepsilon_t$, so that sampling follows $\pi \propto \exp(\text{loss})$ at a temperature of one nat, and \texttt{Exp3} accumulates rewards divided by 10.
Both hold a fixed tilt, with TV to uniform 0.16 and 0.30 at step 40k.
When the updaters instead train a 124M model on the domains they draw and read its losses as rewards, every label is preserved over 5,000 steps, and \texttt{SmoothedMean} tilts further than in simulation, by about 0.07 in TV (Appendix~\ref{app:odm}).

\subsection{The Cutoff Density Locates the \texorpdfstring{Top-$k$}{Top-k} Edge}
\label{sec:phase}

\begin{table*}[t]
\centering
\caption{\textbf{Measured selection regimes of the four released implementations.} Scale $\rho = \mathrm{sd}(s)/T$, expected Jaccard overlap $J$ with top-$k$, inclusion or mixture TV to uniform (set-TV bound for OPUS), regime, and each paper's description. Uniform $J$ is $0.338$ at $N=32$, $k=16$, $0.015$ at $f=0.03$, and $0.052$ at $f=0.10$. OPUS $J$ and $\mathrm{TV}_{\mathrm{inc}}$ come from the order-sampling predictor; ODM rows are simulations; for them uniform means equal domain weights, their TV is measured to equal weights, and every ODM mixture is at TV 0.46--0.59 from the natural Pile mixture.}
\label{tab:methods}
\scriptsize
\setlength{\tabcolsep}{4pt}
\begin{fittab}\begin{tabular}{llcccll}
\toprule
Method & Setting & $\rho = \mathrm{sd}/T$ & $J$ to top-$k$ & TV to unif. & Regime & Paper description \\
\midrule
OPUS & GPT-2L, steps 50--3k ($f=0.5$) & $2.8\text{--}7.6\times 10^{-6}$ & $0.34$ & $\le 4.6\times 10^{-5}\;^\dagger$ & Uniform & Boltzmann sampling ($T=0.9$) \\
DSIR & 128-word chunks ($f=3\% / 6\%$) & $166 / 160$ & $0.920 / 0.931$ & $0.959 / 0.925$ & Top-$k$ & Importance resampling \\
DSIR & Package default ($f=3\%$) & $3{,}096$ & $0.994$ & $0.969$ & Top-$k$ & Importance resampling \\
QuRating & Sampling, $\tau=2$ (paper) & $0.5$ & $0.111$ & $0.186$ & Tilt & Sampling at $\tau=2$ \\
QuRating & Documented command (top-$k$) & $\infty$ & $1.000$ & $0.900$ & Top-$k$ & Sampling at $\tau=2$ \\
ODM & Paper Alg.\ 1 (sim., 10k / 100k) & $0.084 / 0.022$ & --- & $0.030 / 0.008$ & Tilt $\to$ uniform & Closer to equal than Pile \\
ODM & Repo updaters (sim., 40k) & $0.57 / 18.5$ & --- & $0.16 / 0.30$ & Tilt & Bandit mixing (Alg.\ 1) \\
\bottomrule
\multicolumn{7}{l}{\footnotesize $^\dagger$Upper bound on set-level TV over 8 pools; the predicted inclusion TV is about $2\times 10^{-6}$.}
\end{tabular}\end{fittab}
\end{table*}

\begin{figure}[t]
\centering
\includegraphics[width=0.62\textwidth]{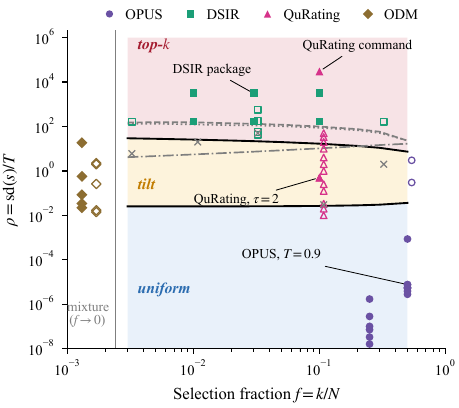}
\caption{\textbf{One order-sampling phase diagram locates all four methods, from $\rho = \mathrm{sd}(s)/T \approx 10^{-8}$ to $3\times 10^{3}$.}
Released and paper configurations (filled markers) and 30 held-out configurations (hollow markers; $\times$ = synthetic) in the $(f, \rho)$ plane, with the Gaussian regime boundaries (solid; blue, orange and red shading marks uniform, tilt and top-$k$) and the top-$k$ edges for DSIR scores on 128-word and 32-word chunks and for log-normal scores (dashed, dotted, dash-dot); ODM mixtures, including Algorithm~1 at steps 10k, 40k and 100k, appear in the $f \to 0$ strip.
Predicted against measured values for the held-out configurations are in Appendix~\ref{app:theory} (Figure~\ref{fig:app-pred}).}
\label{fig:phase}
\end{figure}

Table~\ref{tab:methods} and Figure~\ref{fig:phase} place the four methods on one $(\rho, f)$ diagram.
OPUS sits far below the uniform edge ($\rho \sim 10^{-6}$); DSIR ($\rho = 166$ to $3{,}096$) and QuRating's documented command sit above the top-$k$ edge; QuRating's sampling at $\tau = 2$ ($\rho = 0.5$) and ODM's repository updaters ($\rho = 0.57$ and $18.5$) lie in the tilt region.
DSIR with 128-word chunks lies only just inside top-$k$ despite $\rho = 166$, because its log weights have a heavy left tail (skewness $-17$) that inflates $\mathrm{sd}(\log w)$ and raises the hazard at the cutoff to $h_f = 13.5$, against $2.2$ for Gaussian scores.

The top-$k$ edge depends on the shape of the scores as well as on their spread.
We tested this on 30 held-out configurations, chosen and predicted before any of them was sampled: QuRating at $\tau$ from 0.02 to 100 on four criteria; DSIR pools refit with 32- and 512-word chunks, unigram features, 1,000 hash buckets, and $f = 0.3\%$ or $30\%$; OPUS pools rescaled to $\rho = 0.3$ and 3; rescaled ODM simulations; and synthetic heavy- and left-tailed pools (Appendix~\ref{app:theory}).
We measure the regime of each held-out configuration with $\mathrm{TV}_{\mathrm{bin}}$, the TV between the selected and pool distributions over 100 equal-count score bins, a lower bound on $\mathrm{TV}_{\mathrm{inc}}$.
A rule that uses only $\rho = \mathrm{sd}/T$ and $f$, assuming Gaussian scores, misclassifies 6 of the 25 set selectors; every miss has heavy-tailed or skewed scores, as for DSIR with 32-word chunks ($J = 0.753$, predicted $0.949$) or with 1,000 hash buckets ($J = 0.816$, predicted $0.961$).
A two-number rule that replaces $\mathrm{sd}/T$ by $\mathrm{MAD}/T$ for the uniform edge and by the cutoff hazard $h_f$ for the top-$k$ edge classifies all 25, and also the 5 ODM mixtures.
Evaluating Equation~\eqref{eq:inclusion} on the full score vector reproduces the measured $J$ and TV of every set selector within 0.0043, so the asymptotic formula is already accurate at these pool sizes; for the ODM mixtures the softmax recursion reproduces the mixture by construction and serves only as a consistency check.
A regime check therefore needs the scores near the cutoff, and $\mathrm{sd}(s)/T$ alone can place a heavy-tailed selector in the wrong regime.

\section{Consequences at the Training Level}
\label{sec:train}

At 124M parameters and 49M training tokens, and again at 350M parameters and 1.0B tokens (Section~\ref{sec:train-350m}), changing the regime with the scores held fixed changes the trained model.
On held-out SlimPajama, QuRating's documented top-$k$ command trains a model $0.158 \pm 0.008$ nats worse than sampling at $\tau = 2$, and a DSIR tilt recovers 44\% of the loss that top-$k$ incurs on general Pile text while staying close to top-$k$ on the target (Section~\ref{sec:train-regime}).
The rules we compared within one regime train equivalent models: DSIR resampling and top-$k$ differ by $0.006 \pm 0.006$ nats on the target (Section~\ref{sec:train-dsir}), and released OPUS reproduces uniform training exactly when the two samplers share a random stream (Section~\ref{sec:train-opus}).
Inside the tilt regime the temperature still moves the model: QuRating at $\tau = 0.62$ trains a model $0.042 \pm 0.002$ nats worse than at $\tau = 2$ on SlimPajama and $0.098 \pm 0.022$ nats better on FineWeb-Edu.

\subsection{Experimental Design}
\label{sec:train-design}

We train 124M-parameter GPT-2-style models for 3,000 steps of $8 \times 2{,}049$ tokens (49.15M training tokens per run) with deterministic kernels.
Runs with the same seed share their initialization, and runs that sample also draw their selection with that seed, so the standard errors include the randomness of selection; top-$k$ runs differ across seeds only in initialization and data order.
For each of two methods we compare four selection rules.
\begin{itemize}[leftmargin=1.4em,itemsep=2pt,topsep=3pt]
\item \textbf{DSIR.} From 7.0M 128-word Pile chunks, excluding Wikipedia and Gutenberg, we fit the official DSIR $n$-gram weights against Wikipedia plus PG-19 and select $f = 6\%$ (419,736 chunks) by uniform sampling, released resampling, exact top-$k$, or Gumbel-top-$k$ at $T = 16.4$, a tilt that Equation~\eqref{eq:inclusion} places at $J = 0.30$. Each selected set holds 68.3M to 93.6M tokens, so no data repeats. We evaluate on held-out Wikipedia and PG-19, the target, and on the general Pile.
\item \textbf{QuRating.} From QuRatedPajama-1B shards 0--7 (470,592 fixed-length rows), we select 10\% of tokens by educational value, keeping the domain proportions as the QuRating paper does, by uniform sampling, sampling at $\tau = 2$ as in the paper, top-$k$ as in the documented command, or sampling at $\tau = 0.62$, a tilt chosen for $J = 0.30$. Each selected set holds 43.3M to 44.2M tokens (1.11 to 1.13 epochs). We evaluate mainly on held-out SlimPajama.
\end{itemize}
We fixed the hypotheses and the rule for the equivalence margins before training, and computed the margins from separate calibration runs before examining any main result: each is a quarter of the difference between top-$k$ and uniform sampling, $\delta_D = 0.123$ and $\delta_Q = 0.040$ nats (Appendix~\ref{app:train}).
All differences below are paired over seeds 0--2 at step 3,000, in nats per token (lower is better), and reported as mean $\pm$ standard error.

\begin{figure}[t]
\centering
\includegraphics[width=0.62\textwidth]{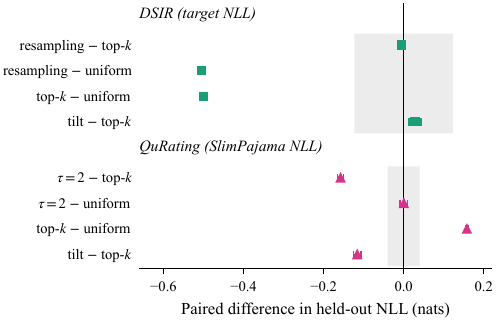}
\caption{\textbf{DSIR resampling trains like top-$k$, while QuRating's top-$k$ command and its sampling at $\tau = 2$ train different models.}
Paired differences at step 3,000 over seeds 0--2, with error bars of $\pm 1$ standard error; lower favors the first selection rule. Target NLL (mean of Wikipedia and PG-19) for DSIR, SlimPajama NLL for QuRating. Gray bands show the equivalence margins $\pm\delta_D = \pm 0.123$ (DSIR) and $\pm\delta_Q = \pm 0.040$ (QuRating). The tilt rules use $J = 0.30$.}
\label{fig:train-effects}
\end{figure}

\begin{table}[t]
\centering
\caption{\textbf{Paired differences in held-out NLL at step 3,000 (seeds 0--2).}
DSIR target NLL is the mean over Wikipedia and PG-19; tests at level 0.05. Both tilts have $J = 0.30$. $^\ast$Listed as exploratory in our design.}
\label{tab:train-tests}
\scriptsize
\setlength{\tabcolsep}{3pt}
\begin{fittab}\begin{tabular}{llll}
\toprule
Comparison & Difference (nats) & Test & Result \\
\midrule
\multicolumn{4}{l}{\emph{DSIR, target NLL}} \\
resampling $-$ top-$k$ & $-0.006 \pm 0.006$ & equivalence ($\pm\delta_D$) & equivalent \\
resampling $-$ uniform & $-0.505 \pm 0.006$ & difference & lower \\
top-$k$ $-$ uniform & $-0.499 \pm 0.006$ & difference & lower \\
tilt $-$ top-$k$ & $+0.028 \pm 0.015$ & tilt in between & not shown \\
\midrule
\multicolumn{4}{l}{\emph{QuRating, SlimPajama NLL}} \\
$\tau{=}2$ $-$ top-$k$ & $-0.158 \pm 0.008$ & difference $> \delta_Q$ & lower \\
tilt $-$ top-$k$ & $-0.116 \pm 0.009$ & tilt in between & between \\
tilt $-$ uniform & $+0.042 \pm 0.011$ & & \\
tilt $-$ $\tau{=}2$ & $+0.042 \pm 0.002$ & & \\
$\tau{=}2$ $-$ uniform$^\ast$ & $+0.0004 \pm 0.009$ & equivalence ($\pm\delta_Q$) & equivalent \\
\bottomrule
\end{tabular}\end{fittab}
\end{table}

\subsection{Changing the Regime Changes the Trained Model}
\label{sec:train-regime}\label{sec:train-qurating}\label{sec:tilt-obs}

\begin{figure}[t]
\centering
\includegraphics[width=0.62\textwidth]{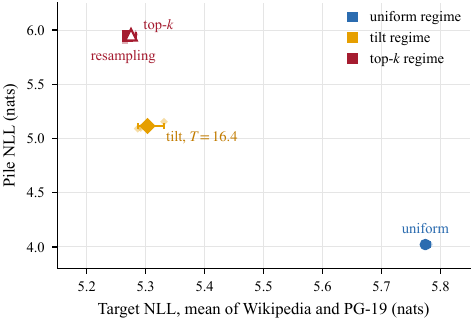}
\caption{\textbf{In DSIR, a $J = 0.30$ tilt recovers 44\% of the general-domain Pile loss of top-$k$, at a target NLL close to that of top-$k$.}
DSIR with uniform sampling, released resampling, exact top-$k$ and a tilt at $T=16.4$, at step 3,000, in the plane of target NLL (mean of Wikipedia and PG-19) and general Pile NLL.
Color gives the regime; large markers show 3-seed means (top-$k$ hollow, as it overlaps resampling), bars the range over seeds 0--2, and faint points individual seeds.}
\label{fig:tilt}
\end{figure}

If the regime matters with the scores held fixed, QuRating's documented command (top-$k$) and sampling at $\tau = 2$ (a moderate tilt) should train measurably different models.
They do: on held-out SlimPajama, sampling at $\tau = 2$ beats top-$k$ by $0.158 \pm 0.008$ nats, well beyond the margin $\delta_Q$ (Table~\ref{tab:train-tests}).
The QuRating paper's Table~1 shows the same ordering on perplexity, with 8.96 for uniform sampling, 8.91 for $\tau = 2$ and 10.59 for top-$k$, so the documented command trains the rule with the higher perplexity, not the one the paper recommends.
Relative to uniform sampling, the top-$k$ model has 0.18 nats lower NLL on FineWeb-Edu but 0.16 and 0.13 nats higher NLL on SlimPajama and Wikipedia.

On SlimPajama, sampling at $\tau = 2$ lies within $\delta_Q$ of uniform sampling ($+0.0004 \pm 0.009$ nats, a comparison our design listed as exploratory).
On FineWeb-Edu, whose content matches the educational-value criterion, sampling at $\tau = 2$ beats uniform sampling by $0.062 \pm 0.015$ nats, with the same sign for all three seeds; it keeps about a third of the top-$k$ gain there without the top-$k$ loss on SlimPajama.

Raising DSIR's temperature into the tilt regime has a similar effect on general text.
Top-$k$, whose selection is 85\% Pile-CC web text, raises NLL on the general held-out Pile by 1.94 nats relative to uniform sampling; the tilt at $T = 16.4$ lowers it by $0.84 \pm 0.03$ nats relative to top-$k$, recovering 44\% of that loss (Figure~\ref{fig:tilt}).
On the target, however, the tilt stays close to top-$k$ ($+0.028 \pm 0.015$ nats, about 6\% of the way toward uniform), so the ordering we had predicted, with the tilt clearly between the two, is not established.

The same $J$ therefore does not place trained models at the same point between uniform and top-$k$: QuRating's $J = 0.30$ tilt lies 73\% of the way toward uniform on SlimPajama, against 6\% for DSIR's on its target.
Where a tilted selection ends up depends on how the evaluation distribution aligns with the upper tail of the scores, so $J$ describes a selection but does not predict the trained model.

\subsection{DSIR Resampling Trains Like \texorpdfstring{Top-$k$}{Top-k}}
\label{sec:train-dsir}

If released resampling acts as top-$k$, as its overlap $J = 0.931$ suggests, the two should train equivalent models, and both should beat uniform sampling.
Both predictions hold (Table~\ref{tab:train-tests}, Figure~\ref{fig:train-effects}).
Released resampling differs from exact top-$k$ by $-0.006 \pm 0.006$ nats, which rules out differences larger than 0.023 nats at the 5\% level, and it beats uniform sampling by $0.505 \pm 0.006$ nats.
The 4\% of examples on which the two rules differ therefore move the target loss by less than 5\% of the effect of selection itself.

Table~3 of \citet{xie2023dsir} reports an average GLUE score of 82.30 for DSIR and 81.38 for top-$k$ DSIR with masked language models, and attributes the difference to resampling trading off relevance and diversity. In causal language modeling we find no such trade-off at either scale.

\subsection{OPUS Trains Like Uniform Sampling}
\label{sec:train-opus}

We trained the official 124M GPT-2 configuration for 2,000 steps (8 of 32 candidates per step, $T = 0.9$) with deterministic kernels and drove the OPUS sampler and a uniform sampler with the same random stream, by sequential maximal coupling (Appendix~\ref{app:opus}).
The two runs selected the same batches in the same order at all 2,000 steps, with bit-for-bit identical checkpoints at steps 0, 500, 1,000, 1,500 and 2,000 and identical final target NLL (4.8559).

This bears on the OPUS paper's ablations, which report single runs. Its Table~7 gives a ten-benchmark average of 41.03 for Boltzmann sampling, 40.49 for greedy top-$k$ and 40.29 for random selection on GPT-2 XL, and its Table~8 gives 39.88, 40.25 and 39.87 at $T = 0.8$, 0.9 and 1.0 on GPT-2 Large. At the released score scale, Boltzmann sampling at each of these temperatures selects like random selection, so the released sampler cannot produce the 0.74-point gain of Boltzmann sampling over random selection or the differences between temperatures.

\subsection{The Effects Persist at 350M Parameters}
\label{sec:train-350m}

We repeated the DSIR and QuRating comparisons with 354M-parameter models trained on 1.0B tokens, with margins fixed as before ($\delta_D = 0.123$, $\delta_Q = 0.055$; Appendix~\ref{app:train350}).
Both findings hold: DSIR resampling and top-$k$ differ by $+0.0001 \pm 0.0004$ nats on the target, against $0.498 \pm 0.003$ nats for selection itself, and top-$k$ trails sampling at $\tau = 2$ by $0.218 \pm 0.003$ nats on SlimPajama, against 0.158 at 124M.
The regime also moves zero-shot accuracy, in both directions: the QuRating top-$k$ model scores 5.6 and 4.1 points higher than the $\tau = 2$ model on ARC-Easy and SciQ and 4.2 points lower on LAMBADA, while DSIR resampling and top-$k$ agree within 1.2 points on all five tasks. Averaged over the five tasks, QuRating's top-$k$ model scores 40.0\% against 39.1\% for $\tau = 2$.

\section{Implementation Faults and a Checklist}
\label{sec:protocol}

When the sampler is almost uniform, errors in the scores do not change the selection, so they cannot be detected from the selected data.
In the released OPUS code we found two such faults.
First, the released data loader shifts targets by one token and the released scorer shifts them again, so candidate and proxy scores use a $t+2$ target while the training loss uses $t+1$.
Second, in sharded Muon scoring, layers whose momentum is held on another rank are treated as identity with unit scale, which changes the scores by a factor of 50 to 100.
At the native temperature this sharding fault leaves the selection unchanged (set TV $\le 5 \times 10^{-6}$); with the temperature calibrated to $\mathrm{std}(s)$, it changes the selection almost completely (set TV $0.98$).

Replaying the sampler at a temperature calibrated to $\mathrm{std}(s)$ exposes both faults, because the selection then follows the scores; Appendix~\ref{app:protocol} builds a five-check protocol on this replay and tests it on four gradient-based selectors.

We suggest that papers on score-based selection report the following:
\begin{enumerate}[leftmargin=1.5em,itemsep=1pt,topsep=3pt]
\item the selection regime of every reported configuration, given by $\mathrm{sd}(s)/T$, the overlap $J$ with top-$k$, and $\mathrm{TV}_{\mathrm{inc}}$ (or mixture TV) to uniform on the scoring pool;
\item for every comparison of scoring rules, or of soft sampling with top-$k$, evidence that the two selections differ;
\item a script that replays the selection step on saved scores and compares its distribution with the intended rule, at the native and at a calibrated temperature.
\end{enumerate}

\section{Related Work}
\label{sec:related}

\paragraph{Score-based selection and mixing.}
Pretraining data are selected by importance resampling \citep{xie2023dsir}, quality ratings \citep{wettig2024qurating,xu2025fire,peng2025dataman}, online gradient alignment \citep{wang2026opus,wang2024greats,fan2026optiselect} and domain mixing \citep{xie2023doremi,albalak2023odm,chen2025aioli}; \citet{albalak2024survey} describe these methods as a utility function combined with a selection mechanism.
\citet{wettig2024qurating} discuss the limits $\tau \to 0$ and $\tau \to \infty$ and normalize rating variance, and \citet{xu2025fire} report that temperatures below QuRating's $\tau = 2$ perform better.
\citet{fan2026optiselect} define the fraction $\kappa_t(\tau)$ of the top-$B$ gain that Boltzmann sampling retains, remark that for standardized utilities it depends on the temperature and the shape of the utility distribution, and check OPUS's reported $2\times$ efficiency under $\kappa_t \approx 1$.
Rank-based and z-scored selectors \citep{loshchilov2016online,fan2026optiselect} avoid dependence on the absolute score scale.
We make the shape dependence quantitative, with a uniform edge set by the mean absolute deviation and a top-$k$ edge set by the hazard at the cutoff, and test both edges on held-out configurations.
We also measure where released implementations sit, which places released OPUS near uniform rather than near top-$k$, and run training controls that change the regime while the scores stay fixed.

\paragraph{Re-evaluations of data selection.}
Benchmark-level studies find that online and self-scoring selectors often fail to beat random selection at equal compute \citep{kaddour2023notrain,xia2025rethinking,fan2026daisy}, with an overhead of about $4.5\times$ for OPUS-style selection \citep{fan2026daisy}, and large testbeds rank curation pipelines by downstream model quality \citep{gadre2023datacomp,li2024dclm,magnusson2025datadecide}.
\citet{kim2026lexical} identify DSIR's length bias and propose length-normalized top-$k$; we confirm their direction on 128-word chunks, show that with whole documents the direction depends on $f$, and add the training equivalence of resampling and top-$k$.
\citet{chen2025aioli} show that data-mixing methods often fail to beat stratified sampling because their mixing-law parameters are mis-estimated; we study score-plus-temperature selectors and measure their selection distributions directly.
\citet{chen2026loom}, \citet{tang2026prism} and \citet{vafaee2026ghostmatch} report gains for reimplemented OPUS in supervised fine-tuning with their own gradient scales; our OPUS findings concern the released pretraining scorer and its default configuration.

\paragraph{Order sampling and weight collapse.}
Our diagnostic uses classical results: asymptotic inclusion probabilities for order sampling \citep{hajek1981sampling,rosen1997asymptotic}, weighted sampling with random keys \citep{efraimidis2006weighted}, the Gumbel-top-$k$ threshold form \citep{kool2019stochastic}, and the degeneracy of exponential weights as the log-weight variance grows \citep{snyder2008obstacles,bengtsson2008curse}.
We apply these formulas to released selectors and derive regime edges that depend on the density at the cutoff.

\paragraph{Implementation audits.}
Audits in reinforcement learning showed that unreported implementation choices can outweigh algorithmic differences \citep{henderson2018deep,engstrom2020implementation}.
We apply this kind of audit to data selection. There, a temperature that flattens the logits makes target offsets and missing optimizer state invisible in the selected data.

\section{Discussion}
\label{sec:discussion}

Whether a score-based selector behaves as uniform sampling, a tilt or top-$k$ is set by the score spread and the score density at the cutoff relative to the temperature, a quantity the papers do not report.
In four released implementations it differs from the papers' descriptions.
Changing it with the scores held fixed changes the trained model at both 124M and 350M parameters; the rules we compared within the uniform and the top-$k$ regimes train equivalent models, and inside the tilt regime the temperature is a hyperparameter in its own right.
A gain reported for a score-based selector should therefore be reported together with the regime of its sampler.

Our conclusions have three limits.
The training controls stop at 350M parameters and 1.0B tokens and report held-out NLL and five zero-shot tasks, whereas the original papers report downstream accuracy at larger scales; the selection-level regimes do not depend on the model for DSIR and QuRating and were measured at the paper's scale for OPUS.
ODM's drift toward equal weights beyond 5,000 steps rests on simulation, and our results concern the released code, which may differ from the code behind the original papers' experiments.

\bibliographystyle{plainnat}
\bibliography{references}

\clearpage
\appendix
\sloppy
\section{Order-Sampling Derivation and Held-Out Prediction Details}
\label{app:theory}

\subsection{Derivation of the Two Regime Edges}

Let $s_1, \dots, s_N$ be candidate scores with mean $\bar{s}$ and standard deviation $\sigma = \mathrm{sd}(s)$, standardized as $x_i = (s_i - \bar{s}) / \sigma$.
Dividing by temperature $T > 0$ gives logits $a_i = \rho x_i + \text{const}$ with $\rho = \sigma / T$; \citet{fan2026optiselect} use $\rho$ for the coefficient of variation of the utilities, a different quantity.
Under Gumbel-top-$k$ sampling without replacement (successive softmax / Plackett--Luce), classical order-sampling asymptotics \citep{hajek1981sampling,rosen1997asymptotic,kool2019stochastic} give large-$N$ inclusion probabilities
\begin{equation}
\pi(x) = 1 - \exp\!\left(-e^{\rho x - \theta}\right), \qquad \mathbb{E}[\pi(X)] = f = k / N.
\end{equation}

\paragraph{Small-$\rho$ expansion (uniform edge).}
At $\rho = 0$, $1 - e^{-e^{-\theta_0}} = f$, so $\lambda_0 \equiv e^{-\theta_0} = -\ln(1 - f)$.
Expanding $\pi(x)$ around $\rho = 0$ with $\mathbb{E}[X] = 0$ yields $\theta = \theta_0 + O(\rho^2)$ and
\begin{equation}
\pi(x) = f + \rho\,\lambda_0\,(1 - f)\,x + O(\rho^2).
\end{equation}
Substituting into the inclusion total variation $\mathrm{TV}_{\mathrm{inc}} = \frac{1}{2}\mathbb{E}\bigl|\pi(X)/f - 1\bigr|$ and expected Jaccard $J \approx A/(2f - A)$ with $A = \mathbb{E}[\pi(X)\mathbf{1}\{X \ge x_f\}]$ gives
\begin{align}
\mathrm{TV}_{\mathrm{inc}} &\approx \rho\,\frac{(1 - f)\lambda_0\,\mathrm{MAD}}{2f}, \qquad \mathrm{MAD} = \mathbb{E}|X|, \\
J &\approx \frac{f}{2 - f} + \rho\,\frac{2\lambda_0(1 - f)\,\mu_+(f)}{(2 - f)^2},
\end{align}
where $\mu_+(f) = \mathbb{E}[X \mid X \ge x_f]$.
Setting $\mathrm{TV}_{\mathrm{inc}} = 0.01$ yields the uniform edge
\begin{equation}
\rho_u(f) = \frac{0.02\,f}{(1 - f)\lambda_0\,\mathrm{MAD}} \xrightarrow{f \to 0} \frac{0.02}{\mathrm{MAD}}.
\end{equation}
Because $\mathrm{MAD}$ lies near $0.6$--$0.8$ for most unimodal distributions and $f / ((1-f)\lambda_0)$ varies only from $1$ ($f \to 0$) to $1.44$ ($f = 0.5$), $\rho_u$ is nearly constant near $0.03$ across shapes.
For set-level TV at small $\rho$, a central limit approximation to the sum of scores inside a $k$-subset gives $\mathrm{TV}_{\mathrm{set}} \approx \rho (\lambda_0 / f)\sqrt{k(1 - f)/(2\pi)}$, which matches exact subset DP at $N = 12$--$16$ within $3\%$ for $\rho \le 0.1$ and reproduces the measured OPUS set TV ($1.35\times 10^{-6}$ predicted vs.\ $1.4\times 10^{-6}$ measured at $\rho = 1.7\times 10^{-6}$, $f=0.25$, $k=4$).

\paragraph{Large-$\rho$ expansion (top-$k$ edge).}
When $\rho$ is large, $\pi(x)$ transitions sharply near the $(1-f)$ quantile $x_f$, with $\theta = \rho x_f + \gamma + o(1)$ where $\gamma \approx 0.5772$ is the Euler--Mascheroni constant.
Changing variables to $u = \rho(x - x_f)$ and approximating the local score density by $p(x) \approx p(x_f)$ around $x_f$, the fraction of top-$k$ items missed is
\begin{equation}
1 - q = \frac{1}{f}\int_{x_f}^{\infty} (1 - \pi(x))\,p(x)\,dx \approx \frac{p(x_f)}{f\,\rho}\int_0^{\infty} \exp\!\left(-e^{u - \gamma}\right)du = \frac{\kappa\, h_f}{\rho},
\end{equation}
where $h_f = p(x_f)/f$ is the standardized score hazard at the cutoff and $\kappa = E_1(e^{-\gamma}) \approx 0.4915$.
Since $J \approx q / (2 - q)$, the condition $J > 0.9$ is $1 - q < 1/19$, giving
\begin{equation}
\rho_k(f) \approx 19\kappa\,h_f \approx 9.34\,h_f,
\end{equation}
or equivalently $T \cdot h_{\mathrm{raw}}(s_f) < 0.107$ in raw score units.
Table~\ref{tab:app-edges} lists exact mean-field roots across reference and empirical score shapes.
Monte Carlo checks over 105 settings ($N=10^5$, 5 shapes $\times$ 3 fractions $\times$ 7 $\rho$ values, 200 seeds each) confirm max $|\Delta J| = 0.002$ and max $|\Delta \mathrm{TV}_{\mathrm{bin}}| = 0.007$.
For small pools ($k \le 1{,}000$) we approximate the finite-$k$ expectation of $J$ by treating the inclusion indicators as independent, a Poisson-binomial count $X$ with $J \approx \mathbb{E}[X/(2k-X)]$. The indicators are in fact dependent: for uniform selection at $N = 32$, $k = 16$ the approximation gives 0.343 against the exact hypergeometric value 0.338, which Table~\ref{tab:methods} uses as the uniform baseline.

\begin{table}[ht]
\centering
\caption{\textbf{Exact mean-field regime boundaries $\rho_u$ and $\rho_k$ across reference and empirical score shapes.} While $\rho_u$ stays near $0.03$, $\rho_k$ spans $4$ to nearly $1{,}000$ depending on tail shape and selection fraction $f$.}
\label{tab:app-edges}
\small
\begin{fittab}\begin{tabular}{lccccc}
\toprule
Score shape & $\rho_u$ ($f=0.01 / 0.5$) & $\rho_k$ ($0.003$) & $\rho_k$ ($0.03$) & $\rho_k$ ($0.3$) & $\rho_k$ ($0.5$) \\
\midrule
Gaussian & $0.025 / 0.036$ & $29$ & $22$ & $11$ & $7.4$ \\
Gumbel (exp.\ tail) & $0.026 / 0.038$ & $12$ & $12$ & $10$ & $8.3$ \\
Student-$t$ ($\nu=3$) & $0.031 / 0.045$ & $6.9$ & $13.5$ & $16$ & $11.5$ \\
Log-normal (right-heavy) & $0.033 / 0.049$ & $4.1$ & $7.3$ & $15$ & $17$ \\
Mirrored log-normal (left-heavy) & $0.035 / 0.050$ & $978$ & $303$ & $39$ & $15$ \\
DSIR, 128-word chunks & $0.036 / 0.051$ & $150$ & $132$ & $58$ & $23$ \\
DSIR package default & $0.094 / 0.130$ & $40$ & $148$ & $582$ & $276$ \\
QuRating \texttt{edu} & $0.025 / 0.036$ & $33$ & $25$ & $11$ & $7.0$ \\
\bottomrule
\end{tabular}\end{fittab}
\end{table}

\paragraph{From selection to the expected gradient.}
Let $g_i$ be the gradient of example $i$ at fixed parameters, with $\|g_i\| \le G$, and let a selector with inclusion probabilities $\pi_i$ form the batch gradient $\hat{g} = \frac{1}{k}\sum_{i \in S} g_i$.
Then $\mathbb{E}[\hat{g}] = \sum_i (\pi_i / k)\, g_i$, and for two selectors
\begin{equation}
\bigl\|\mathbb{E}[\hat{g}] - \mathbb{E}[\hat{g}']\bigr\| \le \frac{G}{k}\sum_i |\pi_i - \pi'_i| = 2G\,\mathrm{TV}(\pi/k, \pi'/k).
\end{equation}
Against uniform selection the right side is $2G\,\mathrm{TV}_{\mathrm{inc}}$, so a uniform-regime selector moves the expected gradient by less than $0.02\,G$.
For one draw, $\|\hat{g}_S - \hat{g}_{\mathrm{Top}_k}\| \le 2G\,(1 - |S \cap \mathrm{Top}_k|/k)$ with $|S \cap \mathrm{Top}_k|/k = 2J_S/(1 + J_S)$ for the realized Jaccard $J_S$; at $J_S = 0.9$ the two batches share 95\% of their examples and differ by at most $0.11\,G$.
The bound holds step by step at fixed parameters; Section~\ref{sec:train} measures how these per-step differences accumulate over training.

\subsection{Held-Out Prediction Test Details}

Thirty held-out configurations were chosen, and their predictions computed, before any held-out sampler ran.
Table~\ref{tab:app-heldout} summarizes results by family.
The full-vector predictor (Equation~\ref{eq:inclusion}) classifies 30/30 regimes and keeps $|\text{error}| \le 0.05$ on 30/30 (maximum error $0.0045$).
The two-number rule (using $\mathrm{MAD}/T$ and cutoff hazard $h_f$ estimated by symmetric quantile differences) achieves 30/30 regimes and 27/30 within $0.05$ (missing two large-$\rho$ 22-domain ODM mixtures where full softmax is needed and the mirrored log-normal pool by $0.054$ in $J$).
The spread-only rule (Gaussian scores, $\rho$ and $f$ only) gets 24/30 regimes and 21/30 within $0.05$, failing on DSIR 32-word chunks (measured $J = 0.753$, predicted $0.949$), DSIR 1,000 hash buckets ($0.816$ vs.\ $0.961$), and four heavy- or left-tailed synthetic pools.

\begin{figure}[ht]
\centering
\includegraphics[width=0.82\textwidth]{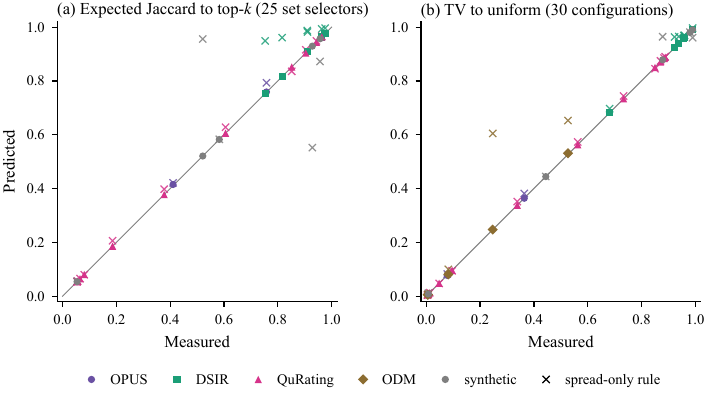}
\caption{\textbf{The full-score order-sampling predictor matches held-out samplers to within $0.005$ across all 30 configurations.}
Predicted against measured expected Jaccard $J$ to top-$k$ (a; 25 set selectors) and TV to uniform (b; all 30 configurations) for the full-vector order-sampling predictor (filled markers) and the spread-only rule ($\times$).}
\label{fig:app-pred}
\end{figure}

\begin{table}[ht]
\centering
\caption{\textbf{Held-out prediction test across 30 configurations.} Regime and maximum error are those of the full-vector order-sampling predictor; the last column counts the regime misses of the Gaussian rule that uses $\rho$ and $f$ only.}
\label{tab:app-heldout}
\small
\begin{fittab}\begin{tabular}{lclccc}
\toprule
Family & $n$ & Configurations & Regime & Max $|\text{err}|$ & Spread-only \\
\midrule
QuRating & 12 & $\tau \in [0.02, 100] \times 4$ criteria, real helpers & 12/12 & $0.0001$ & 0 \\
DSIR & 6 & 32w/512w chunks, unigram, 1k buckets, $f=0.3\%/30\%$ & 6/6 & $0.0008$ & 2 (32w, 1k buckets) \\
OPUS & 2 & GPT-2L step-3000 pools, $T$ rescaled to $\rho \in \{0.3, 3\}$ & 2/2 & $0.0043$ & 0 \\
ODM & 5 & Repo updaters, rescaled rewards (deterministic recursion) & 5/5 & $0.0045$ & 0 (TV err $\le 0.36$) \\
Synthetic & 5 & $t_{2.5}$, log-normal, mirrored log-normal, Gaussian ($N=10^5$) & 5/5 & $0.0009$ & 4 \\
\midrule
Total & 30 & 5 uniform / 16 tilt / 9 top-$k$ measured & 30/30 & $0.0045$ & 6 (two-number rule: 0) \\
\bottomrule
\end{tabular}\end{fittab}
\end{table}

\section{OPUS Measurements, Trajectory Identity, and Implementation Faults}
\label{app:opus}

\paragraph{124M official trajectory (native scale).}
On the official 124M GPT-2 configuration (DistAdam lr $0.008$, Muon lr $0.05$, cosine decay to $0.1$, batch $8 \times 2{,}048$, 12,000 steps on FineWeb), we scored 16 pools per checkpoint ($N=16$, $k=4$, score length $512$, proxy batch $8$, $T=0.9$, projection $8{,}192$).
Validation NLL fell from $6.39$ (step 250) to $4.48$ (step 12,000).
Table~\ref{tab:app-opus-n3} shows that $\mathrm{std}(s)/T$ decays monotonically from $1.7\times 10^{-6}$ to $1.6\times 10^{-8}$, with exact subset-DP set TV to uniform $\le 1.4\times 10^{-6}$ throughout and official-size ($N=128$, $k=32$) analytical set-TV bounds $\le 1.8\times 10^{-5}$.

\begin{table}[ht]
\centering
\caption{\textbf{OPUS native score scale and exact set TV to uniform across the 124M official trajectory (16 pools per checkpoint, $N=16$, $k=4$, $T=0.9$).} Rightmost column reports the analytical set-TV bound on a pool of official size ($N=128$, $k=32$).}
\label{tab:app-opus-n3}
\small
\begin{fittab}\begin{tabular}{cccccc}
\toprule
Step & Val NLL & Median $\mathrm{std}(s)/T$ & Median set TV & Median 1st-draw TV & $128/32$ set-TV bound \\
\midrule
250 & 6.39 & $1.7\times 10^{-6}$ & $1.4\times 10^{-6}$ & $6.8\times 10^{-7}$ & $1.8\times 10^{-5}$ \\
1,000 & 5.67 & $2.8\times 10^{-7}$ & $2.3\times 10^{-7}$ & $1.2\times 10^{-7}$ & $4.8\times 10^{-6}$ \\
3,000 & 5.28 & $1.0\times 10^{-7}$ & $8.1\times 10^{-8}$ & $4.1\times 10^{-8}$ & $9.4\times 10^{-7}$ \\
6,000 & 4.99 & $7.1\times 10^{-8}$ & $5.7\times 10^{-8}$ & $2.9\times 10^{-8}$ & $6.7\times 10^{-7}$ \\
9,000 & 4.68 & $3.3\times 10^{-8}$ & $2.7\times 10^{-8}$ & $1.3\times 10^{-8}$ & $2.7\times 10^{-7}$ \\
12,000 & 4.48 & $1.6\times 10^{-8}$ & $1.3\times 10^{-8}$ & $7.0\times 10^{-9}$ & $2.4\times 10^{-7}$ \\
\bottomrule
\end{tabular}\end{fittab}
\end{table}

\paragraph{Paper-scale GPT-2 Large trajectory and learning-rate control.}
Using OPUS's released \texttt{gpt2-large} model (772M parameters, 708M without embeddings; Muon lr $10^{-2}$ and DistAdam lr $2\times 10^{-3}$, the learning rates the OPUS paper gives for GPT-2 XL, with the learning-rate factor held at 1; 16 uniformly drawn sequences of $8{,}192$ tokens per step on FineWeb), we scored 8 fixed pools ($N=32$, $k=16$, $T=0.9$, auto preconditioner, no projection, summed exactly across 8 layer groups to fit GPU memory) at steps 0 through 3,000 (step 4,000 was not reached due to GPU contention after an OOM at step $\sim 3{,}950$).
Training loss fell from $14.8$ to $3.38$.
Table~\ref{tab:app-opus-e1} gives all checkpoints.
At step 500 (2 pools), multiplying both learning rates by $10\times$ multiplied $\mathrm{std}(s)$ by $10.05\times$ and $10.04\times$, and setting both learning rates to $1$ ($100\times$ Muon lr) multiplied $\mathrm{std}(s)$ by $100.5\times$ and $100.3\times$, confirming that the Muon step-scale factor sets the score scale.

\begin{table}[ht]
\centering
\caption{\textbf{OPUS score scale and set-TV bounds on the GPT-2 Large (772M) trajectory (8 fixed pools per checkpoint, $N=32$, $k=16$, $T=0.9$).}}
\label{tab:app-opus-e1}
\small
\begin{fittab}\begin{tabular}{cccccc}
\toprule
Step & Median $\mathrm{std}(s)/T$ & Max $\mathrm{std}(s)/T$ & Max 1st-draw TV & Max off-diag Gram/$T$ & Max set-TV bound \\
\midrule
0 & $8.6\times 10^{-4}$ & $1.3\times 10^{-3}$ & $5.0\times 10^{-4}$ & $5.9\times 10^{-6}$ & $5.8\times 10^{-3}$ \\
50 & $7.5\times 10^{-6}$ & $1.0\times 10^{-5}$ & $4.3\times 10^{-6}$ & $5.9\times 10^{-10}$ & $4.6\times 10^{-5}$ \\
100 & $5.5\times 10^{-6}$ & $7.7\times 10^{-6}$ & $3.3\times 10^{-6}$ & $5.0\times 10^{-10}$ & $3.4\times 10^{-5}$ \\
250 & $3.9\times 10^{-6}$ & $5.4\times 10^{-6}$ & $2.2\times 10^{-6}$ & $1.8\times 10^{-10}$ & $2.5\times 10^{-5}$ \\
500 & $2.8\times 10^{-6}$ & $3.8\times 10^{-6}$ & $1.5\times 10^{-6}$ & $1.6\times 10^{-10}$ & $1.7\times 10^{-5}$ \\
1,000 & $5.2\times 10^{-6}$ & $6.5\times 10^{-6}$ & $2.5\times 10^{-6}$ & $2.4\times 10^{-10}$ & $3.2\times 10^{-5}$ \\
2,000 & $5.5\times 10^{-6}$ & $7.8\times 10^{-6}$ & $3.1\times 10^{-6}$ & $2.6\times 10^{-10}$ & $3.5\times 10^{-5}$ \\
3,000 & $7.6\times 10^{-6}$ & $8.8\times 10^{-6}$ & $3.5\times 10^{-6}$ & $3.8\times 10^{-10}$ & $4.6\times 10^{-5}$ \\
\bottomrule
\end{tabular}\end{fittab}
\end{table}

\paragraph{Corrected OPUS.}
With next-token targets and a temperature calibrated to the score spread at each step, OPUS selects by its scores.
Over 5 seeds of 1,000 steps it differed from the mean of two uniform runs by $+0.037 \pm 0.028$ nats at $4.96\times$ the wall-clock time; the two uniform runs differed from each other by up to 0.082 nats, so this comparison does not separate corrected OPUS from uniform sampling in either direction.

\paragraph{Identical-trajectory check.}
Under deterministic kernels (math SDPA, \texttt{use\_deterministic\_algorithms(True)}, \texttt{CUBLAS\_WORKSPACE\_CONFIG=:4096:8}), we trained the 124M GPT-2 configuration for 2,000 steps (32-choose-8, $8\times 2{,}048$ tokens, $T=0.9$, projection $8{,}192$, seed~1) with maximal coupling between the OPUS and uniform samplers.
All 2,000/2,000 selected ordered sequences and sets matched, parameters and optimizer states were bit-for-bit identical at steps 0, 500, 1,000, 1,500, and 2,000, endpoint target NLL was identical ($4.855890542268753$), the per-step coupling bounds summed to $0.0232$ along this trajectory (a realized diagnostic, not a probability guarantee), and wall-clock cost was $9{,}436$\,s vs.\ $1{,}954$\,s ($4.8\times$) on one GPU; the OPUS paper reports 4.7\% extra compute for GPT-2 XL on several GPUs with ghost gradients and CountSketch, and more than $3.5\times$ for a naive implementation.

\paragraph{Distribution-matching cross matrix on FineWeb-Edu.}
The OPUS paper's validation-loss comparison on FineWeb-Edu has OPUS select from the score-3 pool while the baselines train on the score-4+5 pool, so a near-uniform selector could win it if the score-3 pool matched the validation data better.
From FineWeb-Edu (\texttt{sample/10BT} shard 000; 382k documents, 394M tokens, 86.1\% score-3 and 13.9\% score-4+5 tokens), we split documents 95\% train / 5\% held out, drew 52.0M training tokens each for score-3 ($P_3$) and score-4+5 ($P_{45}$), and trained 124M models under uniform sampling for 3,000 steps ($8\times 2{,}048$ tokens, 4 paired seeds).
Held-out sets $V_{\mathrm{all}}$, $V_3$, and $V_{45}$ each hold $128\times 2{,}049$ tokens; $V_{\mathrm{all}}$ contained $73.7\%$ score-3 tokens rather than the planned $86\%$.
Table~\ref{tab:app-opus-e2} gives the step-3,000 cross matrix: $P_3$ achieves $4.581 \pm 0.008$ on $V_{\mathrm{all}}$, $4.647 \pm 0.008$ on $V_3$, and $4.519 \pm 0.009$ on $V_{45}$, while $P_{45}$ achieves $4.588 \pm 0.005$, $4.681 \pm 0.004$, and $4.408 \pm 0.001$.
On $V_{\mathrm{all}}$ the two pools tie ($-0.007 \pm 0.009$ nats) while each wins on its own score band, so distribution matching explains little of that comparison.
The difference $D = P_3 - P_{45}$ on $V_{\mathrm{all}}$ is $-0.007 \pm 0.009$; reweighting $V_3$ and $V_{45}$ to the exact 86/14 mix gives $-0.014$ (descriptive).

\begin{table}[ht]
\centering
\caption{\textbf{Uniform-sampling cross matrix on FineWeb-Edu (124M, step 3,000, mean $\pm$ standard error over 4 seeds, nats/token).} $V_{\mathrm{all}}$ contains 73.7\% score-3 tokens.}
\label{tab:app-opus-e2}
\small
\begin{fittab}\begin{tabular}{lccc}
\toprule
Training pool & $V_{\mathrm{all}}$ & $V_3$ & $V_{45}$ \\
\midrule
Score-3 ($P_3$) & $4.581 \pm 0.008$ & $4.647 \pm 0.008$ & $4.519 \pm 0.009$ \\
Score-4+5 ($P_{45}$) & $4.588 \pm 0.005$ & $4.681 \pm 0.004$ & $4.408 \pm 0.001$ \\
Difference ($P_3 - P_{45}$) & $-0.007\;[-0.030,+0.016]$ & $-0.035$ & $+0.111$ \\
\bottomrule
\end{tabular}\end{fittab}
\end{table}

\paragraph{Two implementation faults found by the protocol.}
(1) \emph{Double target shift ($t+2$):} the released loader passes already-shifted $(x_t, x_{t+1})$ pairs into the scorer, which shifts them by one token again, so candidate and proxy scoring optimize $t+2$ prediction across 20/20 verified pools (332,623 positions) while training cross-entropy uses $t+1$.
(2) \emph{Sharded Muon state omission:} under multi-rank Muon ownership ($W \in \{2,4,8\}$, 64 pools at steps 3,000 and 9,000, $N=16$, $k=8$), layers without local momentum are scored with identity preconditioner and scalar $1$, inflating owner-local relative score errors to $55\times$, $82\times$, and $96\times$ for $W=2,4,8$.
At native $T=0.9$, owner-local vs.\ full-state set TV is $\le 5\times 10^{-6}$; at calibrated $T = \mathrm{std}(s)$, set TV rises to $0.975$--$0.981$.
Summing partial per-rank scores over owned layers only restores exact agreement (max relative error $2.4\times 10^{-8}$, calibrated set TV $\le 2.1\times 10^{-8}$).
Additionally, running OPUS under its default \texttt{torch.compile} backend disconnected autograd hooks on 16/16 development pools and 5/6 natural held-out configs, returning all-zero scores and Gram matrices.

\section{DSIR Settings, Length Analysis, Composition, and Normalization Controls}
\label{app:dsir}

All selection-level DSIR checks used the official \texttt{data-selection} 1.0.3 package on the Pile (\texttt{pile-uncopyrighted}, first 1.5\,GB of \texttt{train/00}) with target Wikipedia (\texttt{20231101.en}) plus PG-19 ($\approx 20$M words each).
\emph{Chunked} ($S_{\mathrm{paper}}$), as in the paper, removes Wikipedia and Gutenberg and splits 100k documents into 128-word chunks, dropping chunks under 40 words (642,089 chunks).
\emph{Package default} ($S_{\mathrm{pkg}}$) uses 200k whole documents (176,669 after the package length filter).
In both settings, our replica of \texttt{DSIR.resample} selects element-for-element identical sets to the official output for seed~0 and \texttt{top\_k=True}.

At $f = 3\%$, 88\% of top-$k$ items in $S_{\mathrm{paper}}$ and 99\% in $S_{\mathrm{pkg}}$ are selected in at least 95\% of 20 Gumbel seeds.
Table~\ref{tab:app-dsir-norm} applies the same Gumbel-top-$k$ step to standardized and to length-normalized $\log w$.
Both are tilts: $\mathrm{TV}_{\mathrm{inc}}$ is 6 to 17 times the uniform threshold, while $J$ stays near its uniform value.
At $f = 3\%$, the predicted inclusion rate relative to $f$ falls from 1.81 (128-word chunks) and 2.69 (package defaults) in the top score percentile to 0.007 and 0.02 in the bottom percentile.

\begin{table}[ht]
\centering
\caption{\textbf{DSIR under standardized and length-normalized log weights ($T = 1$).} $J$ and $\mathrm{TV}_{\mathrm{inc}}$ from the order-sampling predictor; Monte Carlo over 20 Gumbel seeds agrees within 0.001 in $J$ and 0.012 in TV.}
\label{tab:app-dsir-norm}
\small
\begin{fittab}\begin{tabular}{llccccccc}
\toprule
& & & \multicolumn{2}{c}{$f = 1\%$} & \multicolumn{2}{c}{$f = 3\%$} & \multicolumn{2}{c}{$f = 10\%$} \\
Setting & Score & $\rho$ & $J$ & TV & $J$ & TV & $J$ & TV \\
\midrule
Chunked & raw $\log w$ & 166 & 0.907 & 0.984 & 0.920 & 0.959 & 0.940 & 0.882 \\
Chunked & standardized & 1 & 0.009 & 0.169 & 0.026 & 0.168 & 0.083 & 0.165 \\
Chunked & length-normalized & 0.47 & 0.009 & 0.144 & 0.026 & 0.143 & 0.082 & 0.139 \\
Package & raw $\log w$ & 3{,}096 & 0.998 & 0.990 & 0.995 & 0.969 & 0.990 & 0.897 \\
Package & standardized & 1 & 0.023 & 0.062 & 0.026 & 0.058 & 0.064 & 0.056 \\
Package & length-normalized & 0.36 & 0.008 & 0.113 & 0.023 & 0.112 & 0.074 & 0.109 \\
\midrule
\multicolumn{3}{l}{Uniform sampling} & 0.005 & 0 & 0.015 & 0 & 0.053 & 0 \\
\bottomrule
\end{tabular}\end{fittab}
\end{table}
Composition at $f = 3\%$: $S_{\mathrm{paper}}$ top-$k$ is 85.4\% Pile-CC and 10.8\% FreeLaw (pool: 30.5\% Pile-CC, 17.4\% PubMed Central, 11.4\% ArXiv); $S_{\mathrm{pkg}}$ top-$k$ is 65.2\% Pile-CC, 23.6\% Wikipedia, and 6.8\% FreeLaw.
Table~\ref{tab:app-dsir-len} shows the length reversal across $f$: under package defaults, top-$k$ favors very long documents at small $f$ (up to $11{,}519$ tokens at $f=0.3\%$) where all selected documents have positive mean per-token log-ratio $\mu > 0$, then drops below the pool median ($394$) to $340$ tokens at $f=50\%$ once the cutoff enters the bulk ($\mu < 0$; 35\% of pool documents have $\mu > 0$).
Length normalization ($\log w / L$) reduces the $f = 3\%$ package top-$k$ median from $2{,}931$ to $521$ tokens.

\begin{table}[ht]
\centering
\caption{\textbf{DSIR top-$k$ median token length (wordpunct tokens) across selection fractions $f$.} Gumbel-resampled sets match these medians within 1 token, except under package defaults at $f = 1\%$ (5,918.5 against 5,909.5 tokens).}
\label{tab:app-dsir-len}
\small
\begin{fittab}\begin{tabular}{lcccccccccc}
\toprule
Setting & Pool med. & $0.3\%$ & $1\%$ & $3\%$ & $6\%$ & $10\%$ & $30\%$ & $50\%$ & $70\%$ & Pearson / Spearman \\
\midrule
Package default & 394 & 11,519 & 5,910 & 2,931 & 1,776 & 1,241 & 530 & 340 & 315 & $-0.48$ / $-0.18$ \\
Chunked (128w) & 159 & 154 & 152 & 151 & 150 & 149 & 148 & 149 & 152 & $-0.86$ / $-0.74$ \\
\bottomrule
\end{tabular}\end{fittab}
\end{table}

\section{QuRating Settings and All Four Criteria}
\label{app:qurating}

We extracted the official selection helpers from \texttt{select\_subset.py} verbatim and ran them on QuRatedPajama-1B shard~0 (58,824 documents, 60.2M tokens; 10\% token budget = 6.02M tokens) across all four quality criteria, both unstratified and stratified by \texttt{source\_domain} (ArXiv, Book, C4, CommonCrawl, Github, StackExchange, Wikipedia).
Table~\ref{tab:app-qur} reports every criterion.
Without \texttt{-{}-sample}, the documented command (\texttt{-{}-temperature 2.0 -{}-normalize}) achieves $J = 1.000$ against exact top-$k$ in all 8 criterion-by-stratification combinations.
With \texttt{-{}-sample} at $\tau = 2$ (20 seeds), $J$ lies between $0.099$ and $0.116$ (uniform baseline $0.052$), pair-of-seed Jaccard is $0.061$--$0.066$, and selection probability rises smoothly by roughly $5\times$ from the lowest rating decile ($0.038$ on \texttt{educational\_value}, unstratified) to the highest ($0.200$).

\begin{table}[ht]
\centering
\caption{\textbf{QuRating selection measurements across all four criteria (QuRatedPajama shard 0, 10\% token budget, 20 seeds).}}
\label{tab:app-qur}
\footnotesize
\setlength{\tabcolsep}{4.5pt}
\begin{fittab}\begin{tabular}{llccccc}
\toprule
Criterion & Stratification & Top-$k$ cmd.\ $J$ & $\tau{=}2$ $J$ [min, max] & Draw-to-draw $J$ & Unif.\ $J$ & Bottom / Top decile rate \\
\midrule
Educational value & None & 1.000 & $0.111\;[0.106, 0.116]$ & 0.066 & 0.052 & $0.038 / 0.200$ \\
Educational value & Domain & 1.000 & $0.108\;[0.100, 0.112]$ & 0.064 & 0.053 & $0.043 / 0.194$ \\
Writing style & None & 1.000 & $0.108\;[0.101, 0.114]$ & 0.065 & 0.053 & $0.039 / 0.195$ \\
Writing style & Domain & 1.000 & $0.100\;[0.092, 0.105]$ & 0.062 & 0.052 & $0.063 / 0.177$ \\
Required expertise & None & 1.000 & $0.116\;[0.111, 0.120]$ & 0.066 & 0.052 & $0.040 / 0.208$ \\
Required expertise & Domain & 1.000 & $0.099\;[0.095, 0.105]$ & 0.061 & 0.053 & $0.043 / 0.151$ \\
Facts \& trivia & None & 1.000 & $0.111\;[0.106, 0.115]$ & 0.066 & 0.052 & $0.038 / 0.199$ \\
Facts \& trivia & Domain & 1.000 & $0.105\;[0.100, 0.110]$ & 0.063 & 0.052 & $0.052 / 0.190$ \\
\bottomrule
\end{tabular}\end{fittab}
\end{table}

\section{ODM Simulation Details}
\label{app:odm}

Per-domain loss curves were measured on CPU using Pythia-160m checkpoints from step 512 to step 32,000 across 17 domains present in \texttt{pile-uncopyrighted} (32 blocks of 1,024 tokens per domain; step-32,000 losses span Github $1.10$ to PhilPapers $3.40$).
The five missing Pile domains were mapped by genre in the primary run and assigned the median loss in a sensitivity check.
We implement Algorithm~1 of \citet{albalak2023odm} as printed: $\varepsilon_0 = 1/K$, $\hat{R}_i = 0$, $\varepsilon_t = \min\{1/K, \sqrt{\ln K/(Kt)}\}$, $\pi_t(D_i) = (1 - K\varepsilon_t)\exp(\varepsilon_{t-1}\hat{R}_i)/\sum_j \exp(\varepsilon_{t-1}\hat{R}_j) + \varepsilon_t$, $G = 8$ draws per step, the reward of a domain summed over its draws, and $\hat{R}_i \leftarrow \alpha \hat{R}_i + (1-\alpha) L_{D_i}/\pi_t(D_i)$ for every drawn domain ($K = 22$, 100k steps, 5 seeds).
The grid varies reward aggregation (sum as printed, or mean as in the repository), initialization (uniform or natural Pile weights), warm-up (0 or 2,000 steps) and $\alpha \in \{0.5, 0.9\}$.
The repository \texttt{SmoothedMean} and \texttt{Exp3} classes are extracted verbatim and fed per-domain mean losses, as in the repository training loop.
A variant with mean rewards, Pile initialization and 2,000 warm-up steps reproduces our earlier repository-matched simulation (TV 0.0075 at 40k).
Only reward aggregation matters for Algorithm~1: initialization and warm-up change TV by at most 0.003.
Under summed rewards the 40k values sit at the uniform edge, with seed ranges that straddle 0.01.
The ODM paper plots cumulative sampling proportions rather than the current weights. Integrating the simulated weights over training gives cumulative TV to equal weights of 0.016 (40k) and 0.011 (100k) for Algorithm~1 as printed ($\alpha = 0.5$), against 0.012 and 0.008 for the current weights, and 0.15 and 0.25 at 40k for \texttt{SmoothedMean} and \texttt{Exp3}, against 0.16 and 0.30.

\begin{table}[ht]
\centering
\caption{\textbf{ODM simulation: TV to uniform (mean over 5 seeds, [min, max] at 40k), logit standard deviation, and TV to the natural Pile mixture.}}
\label{tab:app-odm}
\footnotesize
\setlength{\tabcolsep}{3pt}
\begin{fittab}\begin{tabular}{lccccc}
\toprule
Updater & 10k & 40k [min, max] & 100k & Logit sd (10k / 40k / 100k) & TV to Pile (40k) \\
\midrule
Alg.\ 1, sum, $\alpha=0.5$ (as printed) & 0.030 & $0.012\;[0.008, 0.015]$ & 0.008 & $0.084 / 0.034 / 0.022$ & 0.46 \\
Alg.\ 1, sum, $\alpha=0.9$ (as printed) & 0.018 & $0.010\;[0.009, 0.011]$ & 0.006 & $0.051 / 0.028 / 0.016$ & 0.46 \\
Alg.\ 1, mean, any init.\ and warm-up & 0.014 & 0.008 & 0.005 & $0.042 / 0.021 / 0.014$ & 0.46 \\
Repo \texttt{SmoothedMean} ($\alpha=0.5$) & 0.161 & $0.163\;[0.162, 0.165]$ & 0.165 & $0.60 / 0.57 / 0.56$ & 0.50 \\
Repo \texttt{SmoothedMean} ($\alpha=0.9$) & 0.161 & $0.160\;[0.160, 0.161]$ & 0.164 & $0.59 / 0.56 / 0.55$ & 0.50 \\
Repo \texttt{Exp3} (reward $/10$) & 0.297 & $0.302\;[0.292, 0.309]$ & 0.318 & $8.8 / 18.5 / 28.9$ & 0.59 \\
\bottomrule
\end{tabular}\end{fittab}
\end{table}

\paragraph{Closed loop.}
We trained the 124M GPT-2 configuration for 5,000 steps of $8 \times 2{,}049$ tokens on per-domain streams of the 17 domains of \texttt{pile-uncopyrighted}, drawing the domain of each row from the current policy and using that row's training loss as its reward; the policy update follows each optimizer step.
Algorithm~1 is implemented as printed (uniform start, no warm-up, summed rewards) and \texttt{SmoothedMean} is extracted verbatim with Pile initialization, smoothing 0.5 and 100 warm-up steps; each runs with seeds 0 and 1.
No domain stream was exhausted.
Table~\ref{tab:app-odm-closed} compares TV to uniform with the open-loop simulation on the same 17 domains.
Before these runs we fixed a criterion for the simulation to count as representative: the same regime label and a TV within $\max(0.05, 0.3\,\mathrm{TV}_{\text{open}})$ of the open-loop value, for both updaters at both steps. Algorithm~1 meets it. \texttt{SmoothedMean} keeps its tilt label, but its closed-loop TV is 0.05 to 0.09 higher than in simulation, so the criterion fails: the open-loop simulation understates how far the repository updater tilts.

\begin{table}[ht]
\centering
\caption{\textbf{ODM closed loop: TV to uniform at steps 2,500 and 5,000 (seeds 0 / 1), open-loop simulation on the same 17 domains, and TV to the natural Pile mixture at step 5,000.}}
\label{tab:app-odm-closed}
\footnotesize
\begin{fittab}\begin{tabular}{lcccc}
\toprule
Updater & Closed, 2.5k & Closed, 5k & Open loop (2.5k / 5k) & TV to Pile (5k) \\
\midrule
Alg.\ 1 (as printed) & 0.036 / 0.055 & 0.050 / 0.045 & 0.028 / 0.024 & 0.46 / 0.47 \\
Repo \texttt{SmoothedMean} & 0.266 / 0.252 & 0.249 / 0.265 & 0.172 / 0.199 & 0.47 / 0.53 \\
\bottomrule
\end{tabular}\end{fittab}
\end{table}

\section{Threshold Sensitivity}
\label{app:thresh}

$\mathrm{TV}_{\mathrm{bin}}$ sorts the pool by descending score, assigns rank $r$ to bin $\lfloor rB/N \rfloor$ with $B = 100$, and takes the TV between the bin histogram of the selected items (expected counts from the predictor, or Monte Carlo counts) and that of the pool; it is 0 for uniform selection and $1 - f$ for exact top-$k$.
Table~\ref{tab:app-thresh} relabels 15 main configurations and the 30 held-out configurations under 13 rules. The main configurations are the 8 settings of Table~\ref{tab:methods} other than ODM Algorithm~1 (OPUS, three DSIR settings, two QuRating settings and the two ODM repository updaters), Algorithm~1 with mean rewards at 40k steps (Appendix~\ref{app:odm}), and Algorithm~1 as printed at steps 10k, 40k and 100k with $\alpha = 0.5$ and 0.9.
The chance-corrected rule uses $J^* = (J - J_{\mathrm{unif}})/(1 - J_{\mathrm{unif}})$ (uniform below 0.02, top-$k$ above 0.9) and $\mathrm{TV}/(1 - 1/K)$ for mixtures.
Under every rule, the full-vector predictor and the two-number rule reproduce all 30 measured held-out labels, and the spread-only rule gets 19 to 22 of the 25 set selectors right.
OPUS, both QuRating configurations, DSIR with package defaults and the ODM repository updaters keep their labels under all 13 rules; DSIR with 128-word chunks ($J = 0.920$ and 0.931) becomes a tilt only at $J > 0.95$.

\begin{table}[ht]
\centering
\caption{\textbf{Label changes under alternative regime thresholds} (uniform if TV $< u$, top-$k$ if $J > j$). Main rows are the 15 configurations listed in the text; changed counts are relative to the rule used in the paper ($u = 0.01$, $j = 0.9$).}
\label{tab:app-thresh}
\footnotesize
\begin{fittab}\begin{tabular}{lcccc}
\toprule
Rule & Main rows changed & Held-out changed & Spread-only correct & Held-out labels \\
 & (of 15) & (of 30) & (of 25) & (unif.\ / tilt / top-$k$) \\
\midrule
$u = 0.01$, $j = 0.9$ (paper) & 0 & 0 & 19 & 5 / 16 / 9 \\
$u = 0.005$, $j \in \{0.8, 0.9, 0.95\}$ & 3--5 & 4--9 & 20--22 & 1 / 18--25 / 4--11 \\
$u = 0.01$, $j \in \{0.8, 0.95\}$ & 0--2 & 2--5 & 19--21 & 5 / 14--21 / 4--11 \\
$u = 0.02$, $j \in \{0.8, 0.9, 0.95\}$ & 3--5 & 1--6 & 20--22 & 6 / 13--20 / 4--11 \\
$u = 0.05$, $j \in \{0.8, 0.9, 0.95\}$ & 4--6 & 2--7 & 20--22 & 7 / 12--19 / 4--11 \\
Chance-corrected $J^*$ & 3 & 3 & 19 & 7 / 15 / 8 \\
\bottomrule
\end{tabular}\end{fittab}
\end{table}

\section{Training Controls: Full Results and Per-Seed Values}
\label{app:train}

All 24 main runs (8 selection rules $\times$ 3 seeds) and 4 calibration runs (seed 99) used the 124M GPT-2 architecture, DistAdam/Muon optimizers and cosine schedule, 3,000 steps of $8 \times 2{,}049$ tokens (49.15M training targets, micro-batch 1 with gradient accumulation and flash SDPA, verified bitwise deterministic across repeats), and six fixed held-out evaluation sets ($256 \times 2{,}049$ tokens each); the first DSIR uniform calibration run was evaluated on the three DSIR-side sets only.
The calibration runs set the margins $\delta = \frac{1}{4}|\text{top-}k - \text{uniform}|$, which we fixed before examining any result of the main runs (some main runs had already started): DSIR $5.2514 - 5.7440 = -0.4926 \Rightarrow \delta_D = 0.1232$; QuRating $4.7563 - 4.5971 = +0.1592 \Rightarrow \delta_Q = 0.0398$.
We had planned to add seeds if the standard errors were large; with three seeds they were 0.006 nats for DSIR and 0.008 for QuRating, far below the margins, so no seeds were added.
Because the design allowed a second look after more seeds, we also test each hypothesis at level $\alpha/2$: the DSIR equivalence test ($p = 0.0012$) and the QuRating minimum-effect test ($p = 0.0021$) pass, and the equivalence of QuRating's sampling at $\tau = 2$ and uniform sampling, which the design listed as exploratory, holds narrowly ($p = 0.0247$); the QuRating ordering test ($p = 0.030$) passes at 0.05 but not at 0.025. Restricted to the direction the QuRating paper reports, which the 350M design fixes in advance, the one-sided minimum-effect test gives the same $p$-values.
The general-domain recovery in Figure~\ref{fig:tilt} is $(5.957 - 5.115)/(5.957 - 4.022) = 0.435$ (per seed 0.413, 0.455, 0.439).

Table~\ref{tab:app-train-all} lists step-3,000 means across all six evaluation sets, and Table~\ref{tab:app-train-seeds} gives per-seed values for the primary and main secondary metrics.
For DSIR models trained on 128-word EOT-separated chunks, the three full-document sets (\texttt{slimpj}, \texttt{wiki\_doc}, \texttt{fwedu}) require context-length extrapolation and are reported as descriptive (the uniform DSIR model degrades on these sets between steps 1,000 and 3,000).
We adjusted micro-batching to GPU memory, the run schedule and the evaluation order during the experiment; none of these changes affected a hypothesis, margin or test threshold.

\begin{table}[ht]
\centering
\caption{\textbf{Training controls: mean NLL (nats/token) at step 3,000 for all selection rules on all six held-out sets (seeds 0--2).} Bold indicates each block's primary metric. Values marked $^*$ are full-document sets evaluated on chunk-trained DSIR models and are descriptive only.}
\label{tab:app-train-all}
\small
\begin{fittab}\begin{tabular}{lccccccc}
\toprule
Selection rule & \texttt{tgt\_wiki} & \texttt{tgt\_pg19} & $\mathrm{NLL}_{\mathrm{tgt}}$ & \texttt{pile} & \texttt{slimpj} & \texttt{wiki\_doc} & \texttt{fwedu} \\
\midrule
DSIR: uniform & 5.886 & 5.663 & \textbf{5.774} & 4.022 & $(6.544)^*$ & $(7.250)^*$ & $(7.020)^*$ \\
DSIR: released resampling & 5.493 & 5.045 & \textbf{5.269} & 5.944 & $(6.051)^*$ & $(6.044)^*$ & $(5.678)^*$ \\
DSIR: exact top-$k$ & 5.501 & 5.049 & \textbf{5.275} & 5.957 & $(6.048)^*$ & $(6.064)^*$ & $(5.708)^*$ \\
DSIR: tilt ($T=16.4$) & 5.484 & 5.122 & \textbf{5.303} & 5.115 & $(5.728)^*$ & $(5.989)^*$ & $(5.452)^*$ \\
\midrule
QuRating: uniform & 5.586 & 5.374 & --- & 4.784 & \textbf{4.599} & 5.015 & 4.972 \\
QuRating: $\tau=2$ (paper) & 5.577 & 5.373 & --- & 4.757 & \textbf{4.599} & 5.021 & 4.909 \\
QuRating: top-$k$ (documented) & 5.782 & 5.634 & --- & 4.882 & \textbf{4.757} & 5.143 & 4.791 \\
QuRating: tilt ($\tau=0.62$) & 5.638 & 5.460 & --- & 4.767 & \textbf{4.641} & 5.069 & 4.812 \\
\bottomrule
\end{tabular}\end{fittab}
\end{table}

\begin{table}[ht]
\centering
\caption{\textbf{Per-seed NLL values at step 3,000 for the DSIR and QuRating runs (seeds 0, 1, 2).}}
\label{tab:app-train-seeds}
\scriptsize
\setlength{\tabcolsep}{3pt}
\begin{fittab}\begin{tabular}{lccccccc}
\toprule
Rule (s0/s1/s2) & \texttt{tgt\_wiki} & \texttt{tgt\_pg19} & $\mathrm{NLL}_{\mathrm{tgt}}$ & \texttt{pile} & \texttt{slimpj} & \texttt{wiki\_doc} & \texttt{fwedu} \\
\midrule
DSIR uniform & 5.901/5.883/5.874 & 5.663/5.660/5.666 & 5.782/5.771/5.770 & 4.024/4.029/4.014 & 6.861/6.220/6.552 & 7.660/6.913/7.178 & 7.438/6.615/7.007 \\
DSIR resampling & 5.490/5.491/5.498 & 5.039/5.050/5.046 & 5.265/5.271/5.272 & 5.898/5.969/5.964 & 6.011/6.089/6.054 & 6.015/6.050/6.066 & 5.646/5.692/5.696 \\
DSIR top-$k$ & 5.503/5.507/5.492 & 5.049/5.059/5.041 & 5.276/5.283/5.266 & 5.950/5.977/5.945 & 6.021/6.046/6.076 & 6.066/6.026/6.100 & 5.684/5.699/5.741 \\
DSIR tilt & 5.520/5.465/5.468 & 5.142/5.108/5.116 & 5.331/5.287/5.292 & 5.155/5.091/5.098 & 5.717/5.737/5.729 & 5.997/5.982/5.988 & 5.381/5.484/5.489 \\
\midrule
QuRating uniform & 5.609/5.594/5.554 & 5.394/5.378/5.352 & 5.501/5.486/5.453 & 4.808/4.788/4.758 & 4.595/4.613/4.589 & 5.017/5.022/5.004 & 4.999/4.970/4.946 \\
QuRating $\tau{=}2$ & 5.572/5.550/5.610 & 5.367/5.350/5.402 & 5.469/5.450/5.506 & 4.755/4.741/4.774 & 4.601/4.596/4.601 & 5.044/5.040/4.979 & 4.922/4.938/4.868 \\
QuRating top-$k$ & 5.775/5.757/5.815 & 5.623/5.611/5.667 & 5.699/5.684/5.741 & 4.882/4.851/4.914 & 4.759/4.767/4.745 & 5.127/5.177/5.123 & 4.785/4.811/4.777 \\
QuRating tilt & 5.636/5.645/5.633 & 5.463/5.462/5.453 & 5.549/5.554/5.543 & 4.776/4.750/4.775 & 4.646/4.634/4.643 & 5.061/5.079/5.067 & 4.813/4.810/4.813 \\
\bottomrule
\end{tabular}\end{fittab}
\end{table}

\section{Training Controls at 350M Parameters}
\label{app:train350}

\paragraph{Setup.}
We use the GPT-2 Medium configuration of the released OPUS code (24 layers, width 1,024, 16 heads, 353.5M parameters) with the code's own peak learning rates for this size (DistAdam 0.006, Muon 0.025); all other optimizer settings, the cosine schedule and the deterministic kernels are as at 124M.
Each run trains for 15,259 steps of $32 \times 2{,}049$ tokens (1.0B training targets), runs with the same seed share their initialization, and every rule reads its selected set in a common random order per seed.
\emph{DSIR.} The pool is Pile shards 00--02 without Wikipedia and Gutenberg, 104.3M 128-word chunks, with the same target and official weights as at 124M; each rule selects $f = 6\%$ (6.26M chunks). Released resampling overlaps top-$k$ at $J = 0.931$. The selected sets hold 1.03B (resampling, top-$k$) and 1.39B (uniform) tokens, so no chunk repeats.
\emph{QuRating.} The pool is 144 QuRatedPajama-260B shards spaced evenly over the corpus (9.10M documents, 9.32B Llama tokens); each rule selects 10\% of the tokens by educational value with the domain proportions fixed. Sampling at $\tau = 2$ overlaps top-$k$ at $J = 0.110$, against 0.053 for uniform sampling; each selected set is read 1.17 to 1.20 times.
Evaluation uses $512 \times 2{,}049$ tokens per held-out set. As at 124M, the full-document sets are descriptive for chunk-trained DSIR models.
Zero-shot accuracy comes from our own log-likelihood evaluator in the task formats of lm-evaluation-harness. With length-normalized accuracy, QuRating's top-$k$ model still leads sampling at $\tau = 2$ on ARC-Easy ($+3.7 \pm 0.8$ points) and SciQ ($+1.6 \pm 1.4$), by less than without normalization ($+5.6 \pm 0.9$ and $+4.1 \pm 0.9$); DSIR resampling and top-$k$ stay within 0.7 points on every task.

\paragraph{Margins and tests.}
The margins come from seed-99 calibration runs, fixed before any main run was examined: $\delta_D = \frac{1}{4}|4.2208 - 4.7115| = 0.1227$ and $\delta_Q = \frac{1}{4}|3.6109 - 3.3920| = 0.0547$.
All five tests pass at level 0.05 (Table~\ref{tab:app-350-tests}).
Sampling at $\tau = 2$ is equivalent to uniform sampling on SlimPajama within $\delta_Q$, although all three seeds favor uniform sampling slightly (per seed $+0.011$, $+0.004$, $+0.014$).
On FineWeb-Edu, sampling at $\tau = 2$ beats uniform sampling by $0.130 \pm 0.015$ nats, and top-$k$ beats $\tau = 2$ by $0.083 \pm 0.063$ nats.
The QuRating gap between top-$k$ and $\tau = 2$ on SlimPajama is $0.259$, $0.244$, $0.224$ and $0.218$ nats at 25, 50, 75 and 100\% of training, and the DSIR gap between resampling and top-$k$ on the target is $0.008$, $0.002$, $0.0004$ and $0.0001$ nats.

\begin{table}[ht]
\centering
\caption{\textbf{Paired differences in held-out NLL at 350M parameters, step 15,259 (seeds 0--2).} DSIR target NLL is the mean over Wikipedia and PG-19.}
\label{tab:app-350-tests}
\small
\begin{fittab}\begin{tabular}{llll}
\toprule
Comparison & Difference (nats) & Test & Result \\
\midrule
\multicolumn{4}{l}{\emph{DSIR, target NLL}} \\
resampling $-$ top-$k$ & $+0.0001 \pm 0.0004$ & equivalence ($\pm\delta_D$) & equivalent \\
resampling $-$ uniform & $-0.498 \pm 0.003$ & difference & lower \\
top-$k$ $-$ uniform & $-0.498 \pm 0.003$ & difference & lower \\
\midrule
\multicolumn{4}{l}{\emph{QuRating, SlimPajama NLL}} \\
$\tau{=}2$ $-$ top-$k$ & $-0.218 \pm 0.003$ & difference $> \delta_Q$ & lower \\
$\tau{=}2$ $-$ uniform & $+0.010 \pm 0.003$ & equivalence ($\pm\delta_Q$) & equivalent \\
\bottomrule
\end{tabular}\end{fittab}
\end{table}

\begin{table}[ht]
\centering
\caption{\textbf{Mean NLL (nats/token) at 350M parameters, step 15,259, on all six held-out sets (seeds 0--2).} Bold indicates each block's primary metric. Values marked $^*$ are full-document sets evaluated on chunk-trained DSIR models and are descriptive only.}
\label{tab:app-350-all}
\small
\begin{fittab}\begin{tabular}{lccccccc}
\toprule
Selection rule & \texttt{tgt\_wiki} & \texttt{tgt\_pg19} & $\mathrm{NLL}_{\mathrm{tgt}}$ & \texttt{pile} & \texttt{slimpj} & \texttt{wiki\_doc} & \texttt{fwedu} \\
\midrule
DSIR: uniform & 4.683 & 4.746 & \textbf{4.715} & 3.075 & $(10.164)^*$ & $(11.057)^*$ & $(11.565)^*$ \\
DSIR: released resampling & 4.311 & 4.122 & \textbf{4.217} & 4.715 & $(4.958)^*$ & $(4.995)^*$ & $(4.868)^*$ \\
DSIR: exact top-$k$ & 4.313 & 4.120 & \textbf{4.216} & 4.722 & $(5.045)^*$ & $(5.028)^*$ & $(4.949)^*$ \\
\midrule
QuRating: uniform & 4.321 & 4.427 & --- & 3.660 & \textbf{3.396} & 3.974 & 3.960 \\
QuRating: $\tau=2$ (paper) & 4.338 & 4.451 & --- & 3.650 & \textbf{3.405} & 3.914 & 3.829 \\
QuRating: top-$k$ (documented) & 4.569 & 4.757 & --- & 3.811 & \textbf{3.623} & 4.041 & 3.746 \\
\bottomrule
\end{tabular}\end{fittab}
\end{table}

\begin{table}[ht]
\centering
\caption{\textbf{Zero-shot accuracy at 350M parameters (our evaluator in the task formats of lm-evaluation-harness, mean $\pm$ standard error over seeds 0--2).} Accuracy without length normalization; HellaSwag and PIQA stay near chance at this scale.}
\label{tab:app-350-downstream}
\small
\begin{fittab}\begin{tabular}{lccccc}
\toprule
Selection rule & LAMBADA & ARC-Easy & PIQA & HellaSwag & SciQ \\
\midrule
DSIR: uniform & $0.103 \pm 0.002$ & $0.338 \pm 0.002$ & $0.563 \pm 0.001$ & $0.266 \pm 0.000$ & $0.513 \pm 0.005$ \\
DSIR: released resampling & $0.192 \pm 0.004$ & $0.315 \pm 0.003$ & $0.557 \pm 0.005$ & $0.265 \pm 0.000$ & $0.468 \pm 0.007$ \\
DSIR: exact top-$k$ & $0.189 \pm 0.003$ & $0.315 \pm 0.002$ & $0.555 \pm 0.002$ & $0.265 \pm 0.001$ & $0.479 \pm 0.004$ \\
\midrule
QuRating: uniform & $0.153 \pm 0.003$ & $0.347 \pm 0.002$ & $0.572 \pm 0.006$ & $0.267 \pm 0.001$ & $0.580 \pm 0.006$ \\
QuRating: $\tau=2$ (paper) & $0.154 \pm 0.002$ & $0.367 \pm 0.004$ & $0.573 \pm 0.004$ & $0.269 \pm 0.001$ & $0.592 \pm 0.004$ \\
QuRating: top-$k$ (documented) & $0.112 \pm 0.003$ & $0.422 \pm 0.005$ & $0.561 \pm 0.004$ & $0.272 \pm 0.000$ & $0.633 \pm 0.012$ \\
\bottomrule
\end{tabular}\end{fittab}
\end{table}

\section{Fidelity Protocol: Coverage and Per-Implementation Results}
\label{app:protocol}

The held-out suite evaluated four implementations: released OPUS, OptiSelect \citep{fan2026optiselect}, and the GREATS \citep{wang2024greats} and OPUS implementations of GhostSuite \citep{wang2025ghostsuite}. The fault families were designed by us, and the detector settings were fixed before the held-out configurations were generated.
Each implementation had 8 applicable fault families $\times$ 6 configs (48 faulty) plus 48 legitimate configs:
$F_c$/$F_p$/$F_t$ (candidate, proxy, and training target shifts), $F_m$ (mask omission or over-masking), $F_s$ (missing optimizer state; OPUS, OptiSelect), $F_g$ (detached gradient hook), $F_z$ (all-zero scores), $F_x$ (sampler fault: Gram sign flip on the two OPUS implementations, skipped z-score in OptiSelect, off-by-one top-$k$ in GREATS), $F_d$ (unequal candidate-row loss weights in GREATS), and $F_k$ ($10\times$ scalar preconditioner corruption in GhostSuite OPUS).
Table~\ref{tab:protocol} reports overall detection and false-alarm counts and Youden's $J$, Table~\ref{tab:app-proto-impl} gives per-implementation results, and Table~\ref{tab:app-proto-fam} maps fault families to protocol checks.
Single checks are weaker: the entropy check alone flags 96 of 192 correct configurations, and the gradient check alone misses 49 of 192 faults.
The single missed fault (GhostSuite GREATS, $F_g$) detached a linear layer that did not contribute to GREATS scoring (relative score difference $4.1\times 10^{-7}$); the two false alarms occurred on one state-probe layer in released OPUS and one calibrated replay chi-square test ($p < 0.001$) in GhostSuite OPUS.

\begin{table}[ht]
\centering
\caption{\textbf{Held-out test of the fidelity protocol across 384 configurations (4 implementations $\times$ 48 legitimate + 48 faulty).}
Detected faults out of 192, false alarms out of 192 correct configurations, and Youden's $J$ (detection rate minus false-alarm rate) for the full protocol and three single checks.}
\label{tab:protocol}
\small
\begin{fittab}\begin{tabular}{lccc}
\toprule
Check & Detected & False alarms & Youden \\
\midrule
Full protocol & \textbf{191} & 2 & \textbf{0.984} \\
Gradient only & 143 & 0 & 0.745 \\
Index only & 49 & 1 & 0.250 \\
Entropy only & 108 & 96 & 0.063 \\
\bottomrule
\end{tabular}\end{fittab}
\end{table}

\begin{table}[ht]
\centering
\caption{\textbf{Per-implementation held-out results across 384 held-out configurations (48 faulty + 48 legitimate per implementation).}}
\label{tab:app-proto-impl}
\small
\begin{fittab}\begin{tabular}{lccccc}
\toprule
Implementation & Protocol det. & Protocol FPR & Index det. & Entropy det.\ / FPR & Gradient det. \\
\midrule
OPUS (released) & 48/48 & 1/48 & 0/48 & 48/48 / 48/48 & 36/48 \\
OptiSelect & 48/48 & 0/48 & 20/48 & 6/48 / 0/48 & 36/48 \\
GhostSuite GREATS & 47/48 & 0/48 & 29/48 & 6/48 / 0/48 & 35/48 \\
GhostSuite OPUS & 48/48 & 1/48 & 0/48 & 48/48 / 48/48 & 36/48 \\
\midrule
All (384 configs) & 191/192 (0.995) & 2/192 (0.010) & 49/192 (0.255) & 108/192 / 96/192 & 143/192 (0.745) \\
\bottomrule
\end{tabular}\end{fittab}
\end{table}

\begin{table}[ht]
\centering
\caption{\textbf{Fault family coverage by protocol check across the 192 held-out faulty configurations.}}
\label{tab:app-proto-fam}
\small
\begin{fittab}\begin{tabular}{llcccc}
\toprule
Fault family & Primary catching check(s) & Protocol & Gradient only & Index only & Entropy only \\
\midrule
$F_c$ (candidate shift) & Per-position target + kernel & 24/24 & 24/24 & 10/24 & 12/24 \\
$F_p$ (proxy shift) & Per-position target + kernel & 24/24 & 24/24 & 4/24 & 12/24 \\
$F_t$ (training shift) & Per-position target & 24/24 & 0/24 & 0/24 & 12/24 \\
$F_m$ (mask error) & Per-position target + kernel & 24/24 & 24/24 & 6/24 & 12/24 \\
$F_s$ (missing state; OPUS, OptiSelect) & State probe + kernel & 12/12 & 12/12 & 4/12 & 6/12 \\
$F_g$ (detached layer) & Kernel (+ state probe) & 23/24 & 23/24 & 4/24 & 12/24 \\
$F_z$ (zeroed scores) & Kernel (+ state probe) & 24/24 & 24/24 & 10/24 & 24/24 \\
$F_x$ (sampler fault) & Calibrated sampler replay & 24/24 & 0/24 & 8/24 & 12/24 \\
$F_d, F_k$ (loss norm / precond.) & Kernel & 12/12 & 12/12 & 3/12 & 6/12 \\
\bottomrule
\end{tabular}\end{fittab}
\end{table}

\section{Reproducibility and Compute}
\label{app:repro}

For every experiment, the hypotheses, configurations, tests and decision thresholds were written down before the corresponding measurements were made, and the held-out predictions of Appendix~\ref{app:theory} were computed before any held-out configuration was sampled.
Code, configurations and per-run results will be released with the paper.

\paragraph{Compute.}
All GPU jobs ran on one server with two NVIDIA GPUs: the 124M training controls used 42.7 GPU-h (4.8 for calibration runs, 18.2 for DSIR, 19.6 for QuRating, 0.12 for setup); the OPUS paper-scale and FineWeb-Edu pool runs used 32.9 GPU-h; the fidelity protocol and the trajectory checks used 20.6 GPU-h; the 350M controls used about 200 GPU-h (22 runs, each 8.7 GPU-h when run alone on one GPU, plus evaluation).
The selection-level measurements and the held-out prediction test ran on CPU only.

\end{document}